\pdfoutput=1
\documentclass{article}
\PassOptionsToPackage{numbers,sort&compress}{natbib}
\usepackage[preprint]{icwm}
\usepackage[utf8]{inputenc}
\usepackage[T1]{fontenc}
\usepackage{amsmath,amssymb}
\usepackage{booktabs,array,tabularx,longtable,multirow}
\usepackage{xcolor}
\usepackage{graphicx}
\usepackage{float}
\usepackage{tikz}
\usetikzlibrary{positioning,arrows.meta,fit,calc,shapes,backgrounds}
\usepackage{pgfplots}
\pgfplotsset{compat=1.18}
\usepackage[most]{tcolorbox}
\usepackage{hyperref}
\usepackage[capitalise,noabbrev]{cleveref}
\usepackage{enumitem}
\usepackage{needspace}
\setlist{beginpenalty=10000}
\usepackage[expansion=false]{microtype}
\usepackage{caption}
\usepackage{seqsplit}
\usepackage{xurl}

\hypersetup{pdftitle={ERP-JEPA: A Latent World Model for Planning in Enterprise Software},pdfauthor={Ayush Adarsh, Harshit Samrat, Abhay Shukla, Shivam Kumar, Devyesh Tandon, Abhipray Dohane}}
\hypersetup{colorlinks=true,linkcolor=blue!45!black,urlcolor=blue!45!black,citecolor=blue!45!black}
\definecolor{colData}{HTML}{334155}
\definecolor{colInput}{HTML}{475569}
\definecolor{colEmbed}{HTML}{0F766E}
\definecolor{colEnc}{HTML}{1D4ED8}
\definecolor{colMem}{HTML}{6D28D9}
\definecolor{colPred}{HTML}{B45309}
\definecolor{colVal}{HTML}{15803D}
\definecolor{colTarget}{HTML}{64748B}
\definecolor{colLoss}{HTML}{B91C1C}
\definecolor{colStage}{HTML}{F8FAFC}

\newcommand{\flameicon}{%
  \tikz[baseline=-0.65ex,scale=0.85]{%
    \fill[orange!75,draw=red!65!black,line width=0.25pt]
      (-0.06,0) .. controls (-0.13,0.05) and (-0.06,0.11) .. (0,0.17)
      .. controls (0.07,0.11) and (0.11,0.05) .. (0.06,0) .. controls (0.03,-0.05) and (-0.03,-0.05) .. cycle;}}

\tikzset{
  figmod/.style={draw=#1!70!black,fill=#1!16,rounded corners=3pt,align=center,inner sep=3pt,line width=0.5pt},
  figmodoff/.style={draw=black!25,fill=black!3,rounded corners=3pt,align=center,inner sep=3pt,line width=0.4pt,text=black!45},
  figpanel/.style={draw=black!10,fill=colStage,rounded corners=5pt,inner sep=5pt},
  figarr/.style={-{Stealth[length=2mm]},draw=#1!75!black,line width=0.8pt},
  figtok/.style={draw=#1!65!black,fill=#1!22,rounded corners=1pt,minimum size=0.17cm,inner sep=0pt,line width=0.35pt},
  figtokhi/.style={draw=#1!85!black,fill=#1!38,rounded corners=1pt,minimum size=0.17cm,inner sep=0pt,line width=0.65pt},
  figpred/.style={draw=#1!85!black,fill=#1!8,rounded corners=1pt,minimum size=0.17cm,inner sep=0pt,line width=0.6pt,double,double distance=0.6pt},
  figtarget/.style={draw=#1!80!black,dash pattern=on 1.5pt off 1.2pt,fill=#1!5,rounded corners=1pt,minimum size=0.17cm,inner sep=0pt,line width=0.45pt},
  figlab/.style={font=\sffamily\footnotesize,text=black!65,inner sep=1pt},
  figlabb/.style={font=\sffamily\small,text=black!85,inner sep=1pt},
  figtitle/.style={font=\sffamily\small\bfseries,text=black!65,inner sep=1pt}
}

\newtcolorbox{defbox}[1][]{colback=colEnc!4,colframe=colEnc!70!black,boxrule=0.6pt,left=5pt,right=5pt,top=4pt,bottom=4pt,breakable,#1}
\newtcolorbox{exbox}[1][]{colback=colVal!4,colframe=colVal!70!black,boxrule=0.6pt,left=5pt,right=5pt,top=4pt,bottom=4pt,breakable,#1}
\newtcolorbox{attribbox}[1][]{colback=colPred!5,colframe=colPred!75!black,boxrule=0.6pt,left=5pt,right=5pt,top=4pt,bottom=4pt,breakable,#1}
\newtcolorbox{notebox}[1][]{colback=colData!4,colframe=colData!65!black,boxrule=0.6pt,left=5pt,right=5pt,top=4pt,bottom=4pt,breakable,#1}

\newcommand{\key}[1]{\texttt{\seqsplit{#1}}}
\newcommand{\dvec}[1]{\mathbf{#1}}
\newcommand{\loss}[1]{\mathcal{L}_{\mathrm{#1}}}
\newcommand{\real}{\mathbb{R}}

\newcommand{\code}[1]{\texttt{\detokenize{#1}}}

\title{ERP-JEPA: A Latent World Model for Planning in Enterprise Software}

\author{%
  Ayush Adarsh$^{*}$ \quad Harshit Samrat$^{*}$ \quad Abhay Shukla$^{\dagger}$\\
  \bfseries Shivam Kumar$^{\dagger}$ \quad Devyesh Tandon$^{\dagger}$ \quad Abhipray Dohane$^{\dagger}$\\
  Runtime Agent Labs\\
  \texttt{ayushadarsh2019@gmail.com}, \texttt{harshitsamratcv03@gmail.com},\\
  \texttt{\{abhay,\,shivam,\,devyesh,\,abhipray\}@runtimelabs.io}\\[0.6em]
  \mdseries\url{https://github.com/RuntimeAgentlabs/ERP-JEPA}\\
  \mdseries\url{https://huggingface.co/datasets/Runtimelabs/ERP-56k}
}

\begin{document}
\maketitle
{\let\thefootnote\relax\footnotetext{$^{*}$Equal contribution (first authors). \quad $^{\dagger}$Equal contribution (second authors).}}
\begin{abstract}
Enterprise software hides most of its state: one action can change the visible page while also moving stock, posting ledger entries or breaking a business rule that no page shows. A language-model agent that operates such software through its interface (a computer-use agent) learns whether a plan works only by carrying it out, and a wrong step leaves submitted documents, stock movements and ledger entries that cannot simply be undone. We present ERP-JEPA, a 19.7-million-parameter action-conditioned joint-embedding world model that reads the pages a task starts from, together with the stock and goal fields the database holds at that moment, and rehearses a whole plan in latent space before anything is executed (a \emph{dry run}), predicting which step the system would reject and whether the records end as the task asks. We test whether this dry run helps Qwen3.5-2B, a 2-billion-parameter language model, to plan in two environments: ERPNext, an open-source ERP system, and the telecom domain of $\tau^2$-bench. Shown the dry run, the language model picks the working plan out of five in 84.8\% (ERPNext) and 90.3\% (telecom) of test tasks, against 53.7\% and 40.3\% alone. On ERPNext tasks from a site whose business rules are written in no manual, it reaches 93.5\% against 43.1\%, and 76.9\% when the rules are stated in its prompt. A fixed plan search that uses the dry run as its judge turns the language model's own plans, which work in 3.6\% and 9.3\% of tasks, into plans that work in 50.6\% and 74.6\% when run on the real system. We release ERP-56k, 56,193 recorded plans with the page and the hidden state at every step, together with the code.
\end{abstract}

\section{Introduction}
\label{sec:intro}

\paragraph{Why world models.} Knowing how the world will respond to an action helps an agent plan, especially in situations it has not met before. A \emph{world model} represents an environment's state and predicts how it changes under actions; an \emph{action-conditioned} world model predicts the next state from the current observation, the action and, when available, earlier history \cite{ha2018worldmodels,dreamerv3}. We ask whether a small world model of enterprise software can tell, before anything is run, whether a plan will work, and whether that helps a language model plan.

\paragraph{The ERP problem.} Enterprise resource planning (ERP) software records customers, orders, invoices, stock and payments. It is operated through the pages of its interface, increasingly by computer-use agents (language models that operate software) \cite{erpbench2026,entworld2026}, but the consequence of an action is not limited to the page: typing changes the page and not the database, Save writes the database, and Submit finalises a document, moves stock and posts accounting entries on no visible page. The system can also refuse a step, because a warehouse holds too few units or because the step breaks a business rule of the particular company's installation. A plan of several business steps therefore works or fails for reasons that depend on \emph{hidden state} (stored database rows) as much as on the \emph{visible state} (the page). Such an agent cannot know these consequences for a given installation from text, and a wrong step on a live system writes records that cannot simply be undone. Our main testbed is ERPNext \cite{frappe}, an open-source browser-based ERP system, self-hosted with synthetic records.

\paragraph{Why a JEPA.} A \emph{joint-embedding predictive architecture} (JEPA) \cite{lecun2022} does not generate the next page as text or pixels, unlike generative world models \cite{iris2023,genie2024} and language-model web simulators \cite{chae2025webworld,gu2024webdreamer}. An \emph{encoder} maps a state to a compact vector (a \emph{latent}), and a \emph{predictor} maps the current latent and the action to a predicted latent that is trained to match a target encoder's latent of what really happened \cite{dinowm2024,vjepa2_2025}. ERP state adds one difficulty: it is discrete and exact, whereas the text embeddings we use \cite{qwen3embedding2025} treat numbers like words \cite{wallace2019numbers,thawani2021numbers} and are not exact. ERP-JEPA therefore adds small value losses that are meant to keep exact values recoverable from its latents.

\begin{figure}[t]
\centering
\begin{tikzpicture}[x=1cm,y=1cm,font=\sffamily\footnotesize,
  nd/.style={figmod=#1,minimum height=0.8cm,font=\sffamily\footnotesize},
  lab/.style={font=\sffamily\footnotesize,text=black!65,inner sep=1.5pt}]
\node[figtitle, font=\sffamily\footnotesize\bfseries, anchor=west] at (0,2.5) {(a) One step: predict the next page and the database in latent space};
\node[nd=colData, minimum width=1.9cm] (page) at (0.95,1.55) {page $t$\\[-1pt]visible slots};
\node[nd=colData, minimum width=1.9cm] (act) at (0.95,0.45) {action $u_t$\\[-1pt]\code{click Yes}};
\node[nd=colEnc, minimum width=1.6cm] (enc) at (3.45,1.55) {encoder\\[-1pt]+ memory};
\node[nd=colPred, minimum width=1.7cm, minimum height=1.9cm] (pred) at (5.75,1.0) {predictor};
\node[nd=colPred, minimum width=3.0cm] (pp) at (8.3,1.55) {predicted page};
\node[nd=colVal, minimum width=3.0cm] (pd) at (8.3,0.45) {predicted database};
\node[nd=colTarget, dashed, minimum width=3.15cm] (tp) at (12.2,1.55) {target: true page $t{+}1$\\[-1pt]EMA encoder};
\node[nd=colTarget, dashed, minimum width=3.15cm] (td) at (12.2,0.45) {target: true database\\[-1pt]EMA encoder};
\draw[figarr=colData] (page) -- (enc);
\draw[figarr=colData] (act.east) -- (pred.west |- act);
\draw[figarr=colEnc] (enc) -- (pred.west |- enc);
\draw[figarr=colPred] (pred.east |- pp) -- (pp);
\draw[figarr=colPred] (pred.east |- pd) -- (pd);
\draw[colLoss, line width=0.8pt, <->, >=Stealth] (pp) -- node[above=1.5pt, lab, text=colLoss]{loss} (tp);
\draw[colLoss, line width=0.8pt, <->, >=Stealth] (pd) -- node[above=1.5pt, lab, text=colLoss]{loss} (td);
\begin{scope}[yshift=-3.45cm]
\node[figtitle, font=\sffamily\footnotesize\bfseries, anchor=west] at (0,2.5) {(b) Dry run: rehearse a whole plan on predicted pages, then report a verdict};
\node[nd=colData, minimum width=1.6cm] (look) at (0.85,1.55) {look pages\\[-1pt]real};
\node[nd=colPred, minimum width=1.7cm] (s1) at (4.85,1.55) {page\\[-1pt]predicted};
\node[nd=colPred, minimum width=1.7cm] (s2) at (8.3,1.55) {page\\[-1pt]predicted};
\node[figmodoff, dashed, minimum width=1.7cm, minimum height=0.8cm, font=\sffamily\footnotesize] (s3) at (11.75,1.55) {page\\[-1pt]not reported};
\draw[figarr=colEnc] (look) -- node[above, lab]{1: submit order} (s1);
\draw[figarr=colEnc] (s1) -- node[above, lab]{2: transfer} (s2);
\draw[-{Stealth[length=2mm]}, draw=black!35, dashed, line width=0.8pt] (s2) -- node[above, lab, text=black!45]{3: deliver} (s3);
\node[nd=colLoss, minimum width=6.9cm, minimum height=0.62cm] (ver) at (5.0,0.25) {verdict: ``step 2 is rejected: Insufficient Stock''};
\draw[figarr=colLoss] (s2.south) -- (s2.south |- ver.north);
\node[nd=colMem, minimum width=2.3cm, minimum height=0.6cm] (llm) at (10.35,0.68) {language model};
\node[nd=colVal, minimum width=2.3cm, minimum height=0.6cm] (sea) at (10.35,-0.18) {plan search};
\draw[figarr=colLoss] (ver.east) -- ++(0.3,0) |- (llm.west);
\draw[figarr=colLoss] (ver.east) -- ++(0.3,0) |- (sea.west);
\node[lab, anchor=west] at (llm.east) {reads it as text};
\node[lab, anchor=west] at (sea.east) {uses it as judge};
\end{scope}
\end{tikzpicture}
\caption{\textbf{ERP-JEPA in brief.} (a) One step: from the current page, the action and the memory, the predictor outputs latents for the next page and the database; training matches them to an EMA target encoder's latents of what really happened. (b) Dry run: from the real look pages of a task, the model rehearses a plan on its own predicted pages and returns a verdict, shown to the language model as text or used as the judge of a plan search.}
\label{fig:overview}
\end{figure}
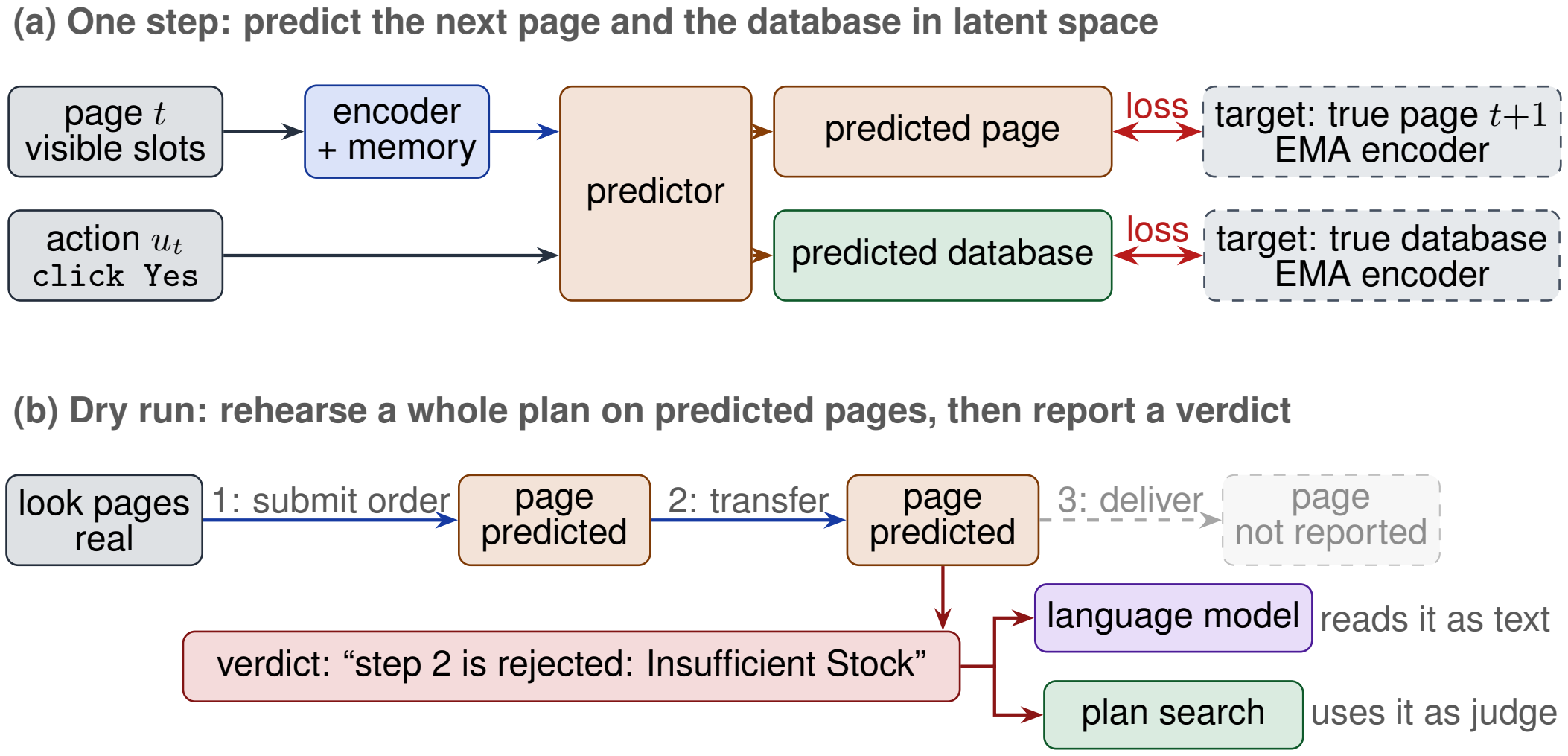

\paragraph{This paper.} \emph{ERP-JEPA} encodes each page as a set of \emph{visible slots} (fields, buttons, tabs, rows, dialogs) and the database as \emph{hidden slots} (stored fields, ledger counts), in the spirit of object-centric world models \cite{kipf2020cswm}, and predicts the latents of both after an action. From the pages a task starts from, which carry the current stock and goal fields read from the database, it rehearses a whole plan on its own predictions, without reading the system again. We call this a \emph{dry run}; its result is a \emph{verdict}: the first step the system would reject and the error message, or that every step is accepted, and whether the records end as the task asks (\cref{fig:overview}). ERP-JEPA has 19.7 million parameters and is trained from scratch on recorded plans. We pair it with Qwen3.5-2B \cite{qwen35_2026}, a 2-billion-parameter language model used as released, in three experiments: choosing the working plan among five, choosing between plans when the rules that decide which one works are not stated, and writing a plan that a search then repairs with the dry run as judge. To check that the result is not specific to our own data, we repeat all three on the telecom domain of $\tau^2$-bench \cite{tau2bench2025}, a public customer-support benchmark, with the same network and training settings.

\Needspace{5\baselineskip}
\paragraph{Contributions.}
\begin{itemize}[leftmargin=1.4em,itemsep=1pt,topsep=2pt]
\item \textbf{Dataset (released).} ERP-56k: 56,193 plans carried out action by action in ERPNext and in the $\tau^2$-bench telecom simulator (800,703 actions), each action with the visible page and the hidden state before and after it, and every plan with its real outcome.
\item \textbf{Model.} ERP-JEPA, an action-conditioned JEPA world model over page slots and database slots, and a dry run that turns its step predictions into a verdict on a whole plan (\cref{sec:architectures,sec:losses}).
\item \textbf{Evaluation.} Three planning experiments with labels from the real system (\cref{sec:evaluation}).
\item \textbf{Findings.} The dry run raises plan-pick accuracy from 53.7\% to 84.8\% and from 40.3\% to 90.3\%; rules seen only in recordings help more than rules stated in words; and a dry-run-guided search raises the share of working plans from 3.6\% to 50.6\% and from 9.3\% to 74.6\% (\cref{sec:results}).
\end{itemize}

\section{Related work}
\label{sec:related}

\paragraph{JEPA and latent world models.} The joint-embedding predictive architecture \cite{lecun2022} predicts in a learned representation space rather than in pixels or tokens; I-JEPA \cite{ijepa2023} and V-JEPA \cite{vjepa2024} learn image and video representations this way, and V-JEPA~2 \cite{vjepa2_2025} post-trains an action-conditioned predictor that plans by matching predicted latents to a goal latent. LeJEPA \cite{lejepa2025} contributes the SIGReg regulariser we use against collapse. Latent world models for planning and control include PlaNet \cite{planet2019}, MuZero \cite{muzero2020}, DINO-WM \cite{dinowm2024}, PLDM \cite{pldm2025}, DreamerV3 \cite{dreamerv3}, TD-MPC2 \cite{tdmpc2} and LeWorldModel \cite{leworldmodel2026}. Recent work on latent and JEPA world models studies what drives planning success \cite{jepaplanning2026}, object-level latent masking \cite{causaljepa2026}, collapse of dynamics information \cite{avljepa2026}, long-horizon and subgoal planning \cite{ffjepa2026,lolwm2026}, behaviour-guided latents \cite{swim2026} and robot policies \cite{vlajepa2026}; Strohm et al.\ \cite{plannable2026} find that when little of the observation moves, which is the regime of most ERP steps, latents can become nearly action-insensitive, and that an inverse-dynamics loss restores them. Object-centric world models represent a scene as a set of slots \cite{kipf2020cswm}, as we do for page elements and database rows. Much of this work studies visual observations or physical control; we apply the same idea to structured, exact-valued software state.

\paragraph{World models of ERP and software.} ERP systems have recently become agent benchmarks. ERPBench \cite{erpbench2026} scores screenshot-only computer-use agents on a live ERP system against ground-truth database values and finds that agents often save a form while writing the wrong stored value; EntWorld \cite{entworld2026} verifies enterprise GUI tasks, including ERP, by SQL checks of database state; and a second ERPBench \cite{erpbenchsim2026} tests LLM decision agents in an ERP business simulation. Public ERP data are process-mining event logs and table exports \cite{bpic2019,berti2021sap,tritscher2022fraud}. These works evaluate agents or record what happened; none learns a model that predicts what an ERP action will do. For general software, web and computer-use benchmarks \cite{webshop2022,mind2web2023,webarena2024,visualwebarena2024,osworld2024,androidworld2025} measure task success, and existing world models predict the visible screen: language models that predict the next web page or its changes as text \cite{chae2025webworld,gu2024webdreamer}, text-based world simulators \cite{wang2024textsim}, and GUI world models that predict the change to the next mobile screen as code \cite{guiworldB} or as action-induced latent information \cite{guiworldC}, with benchmarks for their multi-step consistency \cite{guiworldA}. The nearest enterprise world model, Enterprise-JEPA \cite{enterprisejepa2027}, is an action-conditioned JEPA for text tool calls that predicts coarse, LLM-labelled outcome fields such as execution status. To our knowledge ERP-JEPA is the first world model of an ERP system: it learns from GUI transitions recorded together with the database, predicts both the next page and the database state an action produces (the stock in each warehouse and the state of the records, which it reads once before the plan and then predicts step by step, and further stored fields that no page shows), and is tested by whether its rehearsal of a whole plan helps a language model choose and build plans that work on the live system.

\paragraph{World models as plan checkers.} Tool and web agents are usually scored by task success \cite{taubench2024,tau2bench2025}, and several works let a language model imagine the outcome of candidate actions before acting \cite{gu2024webdreamer,chae2025webworld}. We keep the language model as the planner and use a learned latent world model, trained on recordings of the environment, as the simulator.

\needspace{6\baselineskip}
\section{Environments, tasks and data}
\label{sec:erpnext}
\label{sec:data}

\paragraph{ERPNext.} ERPNext \cite{frappe} is an open-source ERP system built on the Frappe framework and used through a web browser. A business record (a sales order, a delivery note, an invoice) has a \emph{form page} with fields, buttons, tabs and dialogs; actions are opening a page, clicking, typing into a field and pressing keys. A new document is a \emph{draft}; \emph{submitting} finalises it, moves stock for a stock document and posts ledger entries for an accounting document. The database stores record fields, document status, stock per item and warehouse, and ledger entry counts. These stored rows are the \emph{hidden state}; most of them are on no page the user is looking at.

\paragraph{Tasks and plans.} A \emph{task} is a starting situation (an order, the stock in each of four warehouses, the customer's payments) and a goal in words, for example ``Ship sales order SAL-ORD-2026-00363 for Bluepeak Builders in full and bill it in full. Apply the advance the customer has paid to the bill.'' A \emph{plan} is a short list of business steps with arguments, such as \code{submit_order}, \code{transfer} (move units between warehouses), \code{deliver} and \code{invoice}; there are nine step types. A fixed script carries out each business step as several browser actions. A plan \emph{works} when ERPNext accepts every step \emph{and} the database ends as the task asks. Plans fail in three ways: a step is stopped by an error dialog (``Insufficient Stock'' when the source warehouse holds too few units), a button the step needs is not on the page (Submit on an order that is already submitted), or every step is accepted but the records end in the wrong state. Before a plan starts, a task opens up to five \emph{look pages} (the order, the customer, the customer's payments, the stock list of each ordered item, the customer's other orders). With two panels of database values (\cref{sec:architectures}), they are the only description of the situation that ERP-JEPA receives.

\paragraph{Rule tasks.} One group of tasks runs on a site where we installed six business rules with ERPNext's own scripting feature. Which rules apply depends on the customer's group, for example ``orders of Government customers leave from the Finished Goods warehouse only''. The rules appear in no ERPNext manual, so they can only be learned from what the system does (\cref{app:data-details}).

\paragraph{$\tau^2$-bench telecom.} The second environment is the telecom domain of $\tau^2$-bench \cite{tau2bench2025}, a public benchmark for customer-support agents that extends $\tau$-bench \cite{taubench2024}. We use its unmodified simulator in the benchmark's solo mode, where the agent itself holds the customer's phone tools. A task is a support ticket (cannot send MMS, mobile data not working, or no service) caused by one to nine faults at once, such as airplane mode switched on or an unseated SIM card. A plan is a list of tool calls (for example \code{reseat_sim_card}), and it works when the benchmark's own checks hold at the end. A tool call plays the role of a button press; the ``page'' lists what the phone's read tools print, the customer's account data and whether each of the ticket's checks holds now; the hidden state is the simulator's own variables. Every recording starts with two look steps (device and account). The benchmark provides no recordings; ours were made by carrying out plans on its simulator.

\paragraph{The ERP-56k dataset.} ERP-56k holds 56,193 \emph{recordings}: one plan carried out on one task, saved action by action with the page and the hidden state before and after each action, and with the real outcome of the plan (\cref{tab:split-main}). The ERPNext part comes from a self-hosted ERPNext 15.128 deployment with one fictitious company and synthetic records; no real company or personal data are involved. Every plan was carried out in the browser by a script on a freshly restored database, and the tracked database fields were read before and after every action. The dataset is released under CC-BY-4.0; third-party interface text and benchmark content keep their own licences.

\begin{table}[t]
\centering\small
\caption{\textbf{ERP-56k.} A recording is one plan carried out on one task; every action is saved with the page and the hidden state before and after it. ``Plan works'' counts the recordings whose plan works.}
\label{tab:split-main}
\vspace{2pt}
\setlength{\tabcolsep}{6pt}
\begin{tabular}{@{}llrrrrl@{}}
\toprule
\textbf{Environment} & \textbf{Split} & \textbf{Recordings} & \textbf{Tasks} & \textbf{Actions} & \textbf{Plan works} & \textbf{Used for} \\
\midrule
ERPNext & train & 18,880 & 5,993 & 439,721 & 5,722 & training \\
 & development & 1,353 & 280 & 26,257 & 418 & checkpoint and settings \\
 & test & 2,300 & 700 & 41,634 & 766 & all reported results \\
\midrule
Telecom & train & 29,085 & 1,370 & 250,956 & 6,009 & training \\
 & development & 1,090 & 218 & 10,296 & 218 & checkpoint and settings \\
 & test & 3,485 & 697 & 31,839 & 697 & all reported results \\
\midrule
Total & & 56,193 & 9,258 & 800,703 & 13,830 & \\
\bottomrule
\end{tabular}
\end{table}

\paragraph{Splits.} In ERPNext the situation of every task (items, quantities, prices, stock per warehouse, customer, advance) is drawn at random, and item, customer and supplier names are disjoint between the splits; test tasks are new situations of task types seen in training. In telecom no set of faults appears in two splits, so every test ticket is a combination of faults that the model never saw; the benchmark's own 40 test tasks are all in our test split.

\section{Model}
\label{sec:architectures}

ERP-JEPA (\cref{fig:overview}a; detailed diagram in \cref{fig:arch-erp-jepa}) is an action-conditioned joint-embedding predictive architecture. Given the current page, the earlier pages and actions, and an action $u_t$, it predicts latent representations of the next page and of the database state after the action. The prediction targets are latents produced by slowly updated copies of the model's own encoders, so the model predicts, and is scored, in a learned latent space and never generates text or pixels. Its components are
\begin{equation}
\label{eq:components}
\begin{aligned}
&\text{Encoders:} && (\dvec z^p_t,\dvec z^s_t)=\mathrm{Enc}_p(\text{page}_t), \qquad \dvec a_t=\mathrm{Enc}_a(u_t,\dvec z^s_t),\\
&\text{Memory:} && \mathbf M_t=\mathrm{Mem}(\mathbf M_{t-1},\dvec z^p_t,\dvec z^s_t,\dvec a_{t-1}),\\
&\text{Predictor:} && (\hat{\dvec z}^p,\hat{\dvec z}^s,\hat{\dvec h})=\mathrm{Pred}(\dvec z^p_t,\dvec z^s_t,\mathbf M_t,\dvec a_t;\,\mathcal Q),\\
&\text{Targets:} && (\bar{\dvec z}^p,\bar{\dvec z}^s)=\overline{\mathrm{Enc}}_p(\text{page}_{t+1}), \qquad \bar{\dvec h}_j=\overline{\mathrm{Enc}}_h(\text{key}_j,v_{j,\text{next}}),
\end{aligned}
\end{equation}
where $\mathcal Q$ is a set of key-only queries (next-page slot keys and database keys $\text{key}_j$), $\hat{\dvec h}$ are the predicted database-key latents, $v_{j,\text{next}}$ is the value of $\text{key}_j$ after the action, and $\overline{\mathrm{Enc}}$ is an exponential-moving-average (EMA) copy of an encoder. ERP-JEPA has 19,662,894 trainable parameters, latent width $d=256$, up to 192 visible slots per page and a memory of 8 tokens (\cref{tab:hparams}; details in \cref{app:arch}).

\paragraph{Inputs.} A page is a page token and a set of slot records with key, value, kind and six binary flags. Text is mapped to frozen Qwen3-Embedding-0.6B vectors \cite{qwen3embedding2025}; each value also has a 36-number numeric channel (sign, magnitude, decimals, sines and cosines) that encodes the number itself. A shared \emph{slot tokenizer} sums the projected parts into one token of width $d$.

\paragraph{Panels.} A browser page shows only part of what a plan depends on, so every ERPNext page carries two panels of ordinary slots, read from the database at that moment: the stock of the task's items in each warehouse, and the fields in which the task's goal is stated (such as the delivered and billed percentages of the order). The panels are database state made readable once: on the look pages they are inputs, and on every later page the model must predict them, so stock and the state of the order are carried through a whole plan by prediction alone. All other database fields are hidden slots. On telecom a page lists the phone's settings, the customer's account and the current value of each of the ticket's checks.

\paragraph{Encoders, memory and predictor.} The \emph{page encoder} $\mathrm{Enc}_p$ is a 4-layer transformer over the page token and the slot tokens. The \emph{hidden encoder} $\mathrm{Enc}_h$ encodes each database slot alone and only provides targets. The \emph{action encoder} $\mathrm{Enc}_a$ combines the action type, a pointer to the latent of the target slot and the typed text. The \emph{memory} $\mathbf M_t$ reads the page latents by attention and updates through a learned gate. The \emph{predictor} is a 6-layer transformer: the context (page latent, slot latents, memory tokens, action) attends to itself, and each query attends only to the context, so an answer cannot depend on which other keys were asked. A \emph{presence head} gives one logit per queried key, saying whether the key will be on the next page; a small \emph{value head} decodes a latent into a text embedding and numeric features.

\subsection{Dry run: rehearsing a plan}
\label{sec:dryrun}

A dry run rehearses one plan for one task and never touches the real system (\cref{fig:overview}b; \cref{app:dryrun}).

\textbf{Start.} The task's recorded look pages are encoded and the memory is run over them. These are the only real pages the model reads.

\textbf{Steps.} Each business step of the plan is expanded, by the same fixed script that carries it out in the browser, into actions (type, target element, typed text). For each action the predictor is queried with the keys that could be on the next page: the keys of the current page, the keys that followed an action of the same kind in training recordings, and the key of an error dialog. Keys with positive predicted presence form the next page, and their predicted latents are fed back as the current page. Nothing is decoded into text.

\textbf{Rejection.} A step fails in the two ways the real system rejects it: the element the action needs is predicted absent (presence probability $p^{\mathrm{el}}$), or an error dialog is predicted to follow (probability $p^{\mathrm{dlg}}$). An action goes through with probability $p^{\mathrm{ok}}=p^{\mathrm{el}}(1-p^{\mathrm{dlg}})$, and the first action with $p^{\mathrm{ok}}<0.5$ is reported as the rejected step. For a dialog, the reported message is the error text of the training recordings nearest to the predicted dialog latent, with the names of the task's records filled in.

\textbf{Goal.} If no step is rejected, each goal field is read out by comparing its predicted latent with the latents of candidate values. The goal is predicted to be met when the value asked for is the nearest candidate for every goal field.

\textbf{Verdict and score.} The verdict states the rejected step with reason and message, or that all steps are accepted and whether the goal is met. On telecom, where calls are not refused with a dialog, it states the predicted value of each check after the last call. A scalar score, the sum of $\log p^{\mathrm{ok}}$ over actions plus the log-probability of the goal values, is used to rank plans in the search of \cref{sec:evaluation}. The dry run contains no stock arithmetic and no business rule: besides the trained model it uses only the scripts that expand business steps into actions.

\section{Training}
\label{sec:losses}
\label{sec:training}

ERP-JEPA is trained from scratch on the training recordings of one environment, with a weighted sum of nine loss terms (weights in parentheses):
\begin{equation}
\loss{}=w_{\mathrm{pred}}\loss{pred}+\alpha\loss{hid}+\beta\loss{roll}+\eta\loss{dry}+\lambda\loss{sig}+\gamma\loss{IDM}+\delta\loss{exist}+\nu\loss{val}+w_{\mathrm{pval}}\loss{pval}.
\end{equation}
\begin{itemize}[leftmargin=1.4em,itemsep=0pt,topsep=2pt]
\item \textbf{Next page $\loss{pred}$} (1) and \textbf{hidden state $\loss{hid}$} ($\alpha=1$): predicted page-slot and database-key latents match the EMA target latents of what really followed. In $\loss{hid}$, database fields that often change during plans but not in the current step enter once more with weight 2, so that a value such as a stock level is carried unchanged through the steps that do not touch it.
\item \textbf{Rollout $\loss{roll}$} ($\beta=0.5$): the model predicts two further steps from its own predictions \cite{planet2019,tdmpc2}.
\item \textbf{Dry run $\loss{dry}$} ($\eta=1$): after the look pages, every remaining page of a recording is predicted from the model's own previous predicted page, and page latents, database latents and slot presence are matched to the recording at every step.
\item \textbf{SIGReg $\loss{sig}$} ($\lambda=0.02$) pushes latents towards an isotropic Gaussian against collapse \cite{lejepa2025}; \textbf{inverse dynamics $\loss{IDM}$} ($\gamma=1$) recovers the action from the page latents before and after it, which keeps latents action-sensitive \cite{plannable2026}.
\item \textbf{Slot presence $\loss{exist}$} ($\delta=0.5$): which queried keys exist on the next page. Negatives include keys that followed the same kind of action elsewhere in training, and the error dialog whenever none appears.
\item \textbf{Value grounding $\loss{val}$} ($\nu=1$) and \textbf{value matching $\loss{pval}$} (0.5): the value head must decode each slot's value from its latent, and the exact next value from a predicted latent, with a contrastive term \cite{infonce2018} that ranks the true value above others.
\end{itemize}
The dry-run and presence losses are what a verdict rests on: a plan is rejected when a button is predicted to be absent or an error dialog is predicted to appear, many actions after the last real page.

\paragraph{Optimisation.} We train with AdamW \cite{adamw2019} (learning rate $3\times10^{-4}$, betas 0.9/0.95, weight decay 0.05), a 500-update linear warm-up \cite{goyal2017}, cosine decay to 2\% of the peak rate \cite{sgdr2017}, gradient clipping at norm 1.0 \cite{pascanu2013} and bfloat16 precision, for 12,000 updates. A batch holds 32 recordings, each read from its first look page for up to 64 actions. The checkpoint is chosen on the development split. No test data enter training or checkpoint selection. For each environment the model is trained three times with different random seeds; the telecom model uses the same network and training settings (\cref{app:losses,app:hyperparams}).

\section{Experiments}
\label{sec:evaluation}
\label{sec:baselines}

All three experiments ask whether a language model plans better when it is shown ERP-JEPA's dry run. Every label comes from the real system: a plan counts as working only if it was carried out on live ERPNext or on the $\tau^2$-bench simulator and worked there; partly correct plans get no credit.

\paragraph{What each model sees.} The language model (LLM) is Qwen3.5-2B \cite{qwen35_2026} as released, without fine-tuning, sampled at temperature 0.7 and asked once per task, with no voting. Its prompt holds the task, the look pages written out as text, the same panel values that ERP-JEPA's pages carry, a description of every business step, and the plans; for plan pick it also states three general facts (a draft order must be submitted before it is delivered or invoiced; stock cannot go below zero; a delivery or invoice cannot exceed the ordered quantity). On telecom it holds the ticket, the benchmark's manual, the state of the phone and the account, the ticket's checks, the tools and the plans. ERP-JEPA receives the look pages as slots and one plan as actions (\cref{app:prompts}).

\paragraph{Experiment 1: pick the working plan out of five.} Five recorded plans are given, of which exactly one works; its position is random. The test has 300 ERPNext tasks (150 with one ordered item, 150 with two) and 697 telecom tasks. In the arm \emph{LLM + ERP-JEPA}, the verdict of the dry run of each plan is written into the prompt after the plans, introduced as the output of ``a simulator of this system, learned from recordings of earlier work in it'' that ``can be wrong''. The prompt does not tell the language model to follow the verdicts and shows no score.

\paragraph{Experiment 2: the rules are not told.} On ERPNext we use the rule tasks: two plans, one that works and one recorded plan that fails, where which one works depends on the rules of the customer's group. The test has 334 such tasks; 66 further test tasks, in which no recorded plan fails, are not scored. The prompt states neither the rules nor the three general facts, and ERP-JEPA was never given the rules either. A further arm, \emph{rules told}, writes the six rules into the prompt and uses no dry run. On telecom the 697 tasks of experiment 1 are asked with the manual and the tool descriptions withheld; tool names and argument forms remain.

\paragraph{Experiment 3: dry-run-guided plan search.} No plans are given: the language model writes a plan from the task, the pages and the list of steps. A fixed search then edits the plan with the dry run as judge; the language model is not asked again. On ERPNext the search edits the plan at the step the dry run rejects: it removes the step, changes one of its arguments (another warehouse, or a quantity that occurs in the task or in a predicted message), or inserts one step before it; the three plans the dry run rates best are kept, for at most eight rounds. On telecom the search appends a known tool call or deletes a step, and rates a plan by the predicted probability that the ticket's checks hold plus the share of \emph{necessary conditions} it meets (element values that accompany a satisfied check in the training recordings). Neither search contains hand-written stock arithmetic or business rules (the necessary conditions are learned from training recordings); both were fixed on the development splits and stop when the dry run predicts that the plan works (\cref{app:search}). The final plan is run once on the real system: a live ERPNext site set to the task's starting situation, or the benchmark's simulator. The test has 634 ERPNext tasks (the 300 plan-pick tasks and the 334 rule tasks, rules not told) and 697 telecom tasks.

\paragraph{Control: another task's pages.} The claim behind ERP-JEPA is that it is a world model: given the current state and a plan, it predicts what will happen. A cheaper explanation of any gain would be that it has only learned which plans tend to work, and would say the same whatever the pages show. The control separates the two. Everything is kept (the task, the plans, the language model and its prompt, including the task's own pages as text) except one thing: ERP-JEPA rehearses the plans from the look pages of \emph{another} task of the same type (for rule tasks of the same customer group, on telecom of the same ticket type); on ERPNext the records named in a plan are replaced by those of that task. Its verdicts then describe the wrong situation, and these are what the language model is shown. If the gain survives, ERP-JEPA was not using the state; if it disappears, the gain came from predicting this plan in this situation. Because the other task is of the same type, we do not expect the whole gain to disappear.

\paragraph{Reporting.} \emph{LLM + ERP-JEPA} is run once with each of the three trained models, each time with a fresh answer of the language model; we report the mean and sample standard deviation, which includes the language model's sampling noise. In the plan search the three runs start from the same plans written by the language model. The other arms are single runs (the control with the first trained model). Settings were fixed on the development splits; each test split was scored once.

\section{Results}
\label{sec:results}

\begin{table}[t]
\centering\small
\caption{\textbf{Test splits of ERPNext and $\tau^2$-bench telecom.} Percentage of tasks solved. \emph{LLM alone}: Qwen3.5-2B without a dry run. \emph{LLM + ERP-JEPA}: mean $\pm$ standard deviation over three ERP-JEPA training runs. \emph{Control}: ERP-JEPA rehearses from another task's pages (one run). In row 3 the final plan is carried out on live ERPNext or run on the benchmark's simulator.}
\label{tab:results-erp}\label{tab:results-tau}
\vspace{2pt}
\setlength{\tabcolsep}{6pt}
\begin{tabular}{@{}p{6.4cm}rccc@{}}
\toprule
\textbf{Experiment} & \textbf{Tasks} & \textbf{LLM alone} & \textbf{LLM + ERP-JEPA} & \textbf{Control} \\
\midrule
\multicolumn{5}{@{}l}{\emph{ERPNext}} \\
1. Pick the working plan out of 5 & 300 & 53.7 & \textbf{84.8 $\pm$ 1.1} & 38.7 \\
2. Rule tasks, rules not told (pick 1 of 2 plans) & 334 & 43.1 & \textbf{93.5 $\pm$ 1.5} & 60.2 \\
3. Own plan, dry-run-guided plan search & 634 & 3.6 & \textbf{50.6 $\pm$ 4.1} & 6.5 \\
\midrule
\multicolumn{5}{@{}l}{\emph{$\tau^2$-bench telecom}} \\
1. Pick the working plan out of 5 & 697 & 40.3 & \textbf{90.3 $\pm$ 1.7} & 44.3 \\
2. Same tasks, manual not told & 697 & 32.7 & \textbf{95.0 $\pm$ 1.1} & 40.2 \\
3. Own plan, dry-run-guided plan search & 697 & 9.3 & \textbf{74.6 $\pm$ 8.7} & 31.9 \\
\bottomrule
\end{tabular}
\end{table}

\paragraph{1. The dry run makes the language model a much better judge of plans} (\cref{tab:results-erp}). Shown ERP-JEPA's verdicts, Qwen3.5-2B picks the working plan out of five in 84.8\% of ERPNext tasks instead of 53.7\%, and in 90.3\% of telecom tasks instead of 40.3\%. The gain on the same tasks is $+31.1$ points on ERPNext (95\% interval over tasks 25.1 to 37.0) and $+50.0$ points on telecom. When the rules or the manual are withheld the gain is larger still: 43.1\%$\to$93.5\% on the rule tasks and 32.7\%$\to$95.0\% on telecom.

\paragraph{2. Rules learned by watching help more than rules stated in words.} The six site rules are in no manual, and ERP-JEPA was never given them; it only saw the system enforce them in training recordings. The language model that is not told the rules but is shown the dry run reaches 93.5\%. With the six rules written out in its prompt and no dry run it reaches 76.9\% (\cref{tab:breakdown-erp}): knowing a rule in words is not the same as working out what it does to a particular plan on a particular order. On telecom, withholding the manual lowers the language model alone from 40.3\% to 32.7\%, whereas with the dry run and no manual it reaches 95.0\%, above the 90.3\% it reaches with both.

\paragraph{3. The gains hold on situations absent from training.} No telecom test ticket has a combination of faults that occurs in training, and the numbers above are for those 697 tickets. On the benchmark's own 40 test tasks the pair (LLM + ERP-JEPA) reaches 87.5 $\pm$ 2.5\% with the manual and 91.7 $\pm$ 7.2\% without, against 32.5\% and 42.5\% for the language model alone; on the 231 tickets with six or more faults, 90.6 $\pm$ 0.7\% and 96.0 $\pm$ 1.6\% against 33.3\% and 28.6\% (\cref{tab:subsets-tau}). On ERPNext the test tasks are new random situations of the task types seen in training.

\paragraph{4. The gains come from reading the task.} The control tests another explanation of the gains, that ERP-JEPA only matches plan patterns. A pattern matcher would keep its score when the pages are swapped; a model that predicts from the state must lose it. The pair falls from 84.8\% to 38.7\% on ERPNext plan pick, below the language model alone, and from 90.3\% to 44.3\% and from 95.0\% to 40.2\% on telecom. On the rule tasks the other task has the same customer group, hence the same rules, and the control reaches 60.2\%. The control shows that the gain depends on the task's own pages; it is not meant to remove the whole gain.

\paragraph{5. Dry-run-guided search turns failing plans into working ones.} Writing a plan itself, the language model rarely produces one that works: 3.6\% of ERPNext and 9.3\% of telecom tasks. The search edits that plan with the dry run as judge; the final plan is run once on the real system. This gives 50.6 $\pm$ 4.1\% on ERPNext and 74.6 $\pm$ 8.7\% on telecom. With another task's pages the same search reaches 6.5\% and 31.9\%: the search needs a judge that predicts the task at hand.

\section{Does ERP-JEPA really rehearse the plan, and does it matter?}
\label{sec:rehearse}

\begin{table}[t]
\centering\small
\caption{\textbf{ERPNext, test split} (mean $\pm$ standard deviation over three trained models). \emph{Top:} predicted against recorded state after $h$ actions of a dry run. \emph{Bottom:} tasks solved (\%), verifier in place of ERP-JEPA.}
\label{tab:rehearse}
\vspace{2pt}
\setlength{\tabcolsep}{6pt}
\begin{tabular}{@{}lcccc@{}}
\toprule
 & $h=1$ & $h=5$ & $h=10$ & $h=20$ \\
\midrule
Slots on the page (F1) & 98.6 & 99.1 & 97.8 & 97.5 $\pm$ 0.2 \\
Panel values, exact (\%) & 100.0 & 100.0 $\pm$ 0.1 & 94.9 $\pm$ 2.2 & 87.4 $\pm$ 3.9 \\
Hidden document status, exact (\%) & 100.0 & 100.0 & 99.9 $\pm$ 0.1 & 99.4 \\
Hidden stock quantity, exact (\%) & 96.2 $\pm$ 1.3 & 96.9 $\pm$ 0.7 & 89.1 $\pm$ 3.5 & 78.1 $\pm$ 5.7 \\
\bottomrule
\end{tabular}

\vspace{6pt}
\begin{tabular}{@{}lccc@{}}
\toprule
\textbf{Experiment} & \textbf{LLM alone} & \textbf{LLM + verifier} & \textbf{LLM + ERP-JEPA} \\
\midrule
1. Pick the working plan out of 5 & 53.7 & 54.4 $\pm$ 0.8 & \textbf{84.8 $\pm$ 1.1} \\
2. Rule tasks, rules not told & 43.1 & 67.4 $\pm$ 0.9 & \textbf{93.5 $\pm$ 1.5} \\
3. Own plan, dry-run-guided plan search & 3.6 & 6.8 $\pm$ 0.4 & \textbf{50.6 $\pm$ 4.1} \\
\bottomrule
\end{tabular}
\end{table}

\paragraph{The rehearsed state matches the real one.} On all 2,300 recorded test plans, ERP-JEPA reads the look pages and then predicts every later page from its own predictions. \Cref{tab:rehearse} (top) compares the predicted state with the recorded one after $h$ actions; values are read as in the dry run's goal check and count only if exact (\cref{app:dryrun}).

\paragraph{A network that does not rehearse falls far behind.} The \emph{verifier} is a transformer of similar size (20.7 million parameters) with the same inputs, page encoder design, training recordings and training settings (\cref{app:verifier}). In one pass it says whether each step is accepted and the goal met; it predicts no page and no database value, so it cannot say what the stock or the order will be after a plan. In place of ERP-JEPA (\cref{tab:rehearse}, bottom) it helps the language model far less: the gain comes from predicting the state step by step.

\section{Conclusion and limitations}
\label{sec:conclusion}

We presented ERP-JEPA, a small world model of how the visible page and the hidden records of an enterprise system respond to an action, and a dry run that rehearses a whole plan on its predictions. In ERPNext and in the telecom domain of $\tau^2$-bench, showing the dry run to a small language model improves its planning in every experiment. The language model picks the working plan among the candidates far more often. On tasks decided by rules it was not told, it does better with the dry run than with the rules stated in words. A search guided by the dry run turns its own plans, which rarely work, into plans that work on the real system many times more often. A world model trained on recordings of a system can predict, in latent space, how that system will change under a sequence of actions. We release ERP-56k and the code.

\paragraph{Limitations and future directions.} The data are synthetic: the ERPNext site holds one fictitious company with synthetic records and scripted tasks, and the telecom domain is a simulator. Only one language model was tested. ERP-JEPA should next be tested on real deployments with real business data and on more enterprise systems. How the architecture scales with more data and more parameters also remains to be studied.

\begin{ack}
This work received no external funding. The authors declare no competing interests.
\end{ack}

\appendix
\crefalias{section}{appendix}\crefalias{subsection}{subappendix}\crefalias{subsubsection}{subsubappendix}
\raggedbottom
\section{Notation and glossary}
\label{app:notation}

\Cref{tab:notation} lists the symbols used in the paper, grouped by where they appear, and \cref{tab:glossary} defines the main terms. Every symbol is also explained where it is first used.

\newcommand{\notegroup}[1]{\multicolumn{2}{@{}l}{\textit{#1}}\\[1pt]}

\begin{longtable}{@{}>{\raggedright\arraybackslash}p{3.6cm} >{\raggedright\arraybackslash}p{9.6cm}@{}}
\caption{\textbf{Notation.}}\label{tab:notation}\\
\toprule
Symbol & Meaning \\
\midrule\endfirsthead
\toprule
Symbol & Meaning \\
\midrule\endhead
\bottomrule\endfoot
\notegroup{Data and sizes (\cref{sec:data,sec:architectures})}
$t$, $u_t$ & step index; action at step $t$ (a type, such as click, fill, key press or navigate; a target slot key; a text) \\
$\text{page}_t$, $\text{page}_{t+1}$ & visible page before and after the action of step $t$ \\
$\text{key}_j$, $v_{j,\text{next}}$ & database key $j$ and its value after the action \\
$N$, $N'$ & visible slots on the current and next page; $N\le192$ \\
$H$ & tracked database slots in a step; $H\le96$ in training (changed slots always kept), up to 192 on the development split \\
$d$, $E$, $F$, $M$ & model width ($d=256$), frozen text-embedding size ($E=1{,}024$), numeric-feature size ($F=36$), memory tokens ($M=8$) \\
\midrule
\notegroup{Model (\cref{sec:architectures}, \cref{app:arch})}
$\mathrm{Enc}_p$, $\mathrm{Enc}_h$, $\mathrm{Enc}_a$ & page encoder, hidden-database encoder, action encoder \\
$\overline{\mathrm{Enc}}_p$, $\overline{\mathrm{Enc}}_h$ & EMA target copies of the encoders \\
$\mathrm{Mem}$, $\mathbf M_t$ & gated memory update, reset at the start of every recording; memory state at step $t$ ($\real^{M\times d}$) \\
$\mathrm{Pred}$, $\mathcal Q$ & predictor; its set of key-only queries (next-page page token, next-page slot keys, absent-candidate keys, database keys) \\
$q_i$, $q_j$ & the predictor's output at the query for next-page slot $i$ and for database key $j$ \\
$\dvec z^p_t$, $\dvec z^s_t$ & page latent ($\real^d$) and visible-slot latents ($\real^{N\times d}$) from $\mathrm{Enc}_p$ \\
$\dvec h_j$ & latent of database slot $j$ from $\mathrm{Enc}_h$ ($\real^d$) \\
$\dvec a_t$ & action latent from $\mathrm{Enc}_a$ ($\real^d$) \\
$\hat{\dvec z}^p$, $\hat{\dvec z}^s$, $\hat{\dvec h}$ & predicted latents of the next page token, next-page slots and database keys \\
$\bar{\dvec z}^p$, $\bar{\dvec z}^s$, $\bar{\dvec h}$ & target latents from the EMA copies \\
$\mathrm{head}_v$, $\mathrm{head}_h$ & predictor output heads for page-slot queries and database queries \\
$\rho_i$, $\boldsymbol\zeta$ & keep gate of next-page slot $i$; memory update gate \\
$g_v$, $g_n$; $\hat{\dvec v}$, $\hat{\dvec n}$ & value head, text part ($\real^d\to\real^E$) and numeric part ($\real^d\to\real^F$); its outputs $\hat{\dvec v}=g_v(\dvec x)$, $\hat{\dvec n}=g_n(\dvec x)$ for a latent $\dvec x$ \\
$f_{\mathrm{IDM}}$ & inverse-dynamics head (trained, not used in the dry run) \\
$m_k$, $K$ & EMA decay at update $k$, $m_k=1-(1-0.996)\tfrac12(1+\cos(\pi k/K))$, rising from 0.996 to 1; $K=12{,}000$ updates \\
\midrule
\notegroup{Training (\cref{sec:losses}, \cref{app:losses})}
$\loss{pred}$, $\loss{hid}$, $\loss{roll}$, $\loss{dry}$, $\loss{sig}$ & latent-prediction losses: next page, hidden state, multi-step rollout, dry run, SIGReg \\
$\loss{IDM}$, $\loss{exist}$ & inverse dynamics; slot presence \\
$\loss{val}$, $\loss{rec}$, $\loss{nce}$ & value grounding, $\loss{val}=\loss{rec}+\nu_{\mathrm{nce}}\loss{nce}$: reconstruction and contrastive parts \\
$\loss{pval}$ & value matching on predicted latents \\
$w_{\mathrm{pred}}$, $\alpha$, $\beta$, $\eta$, $\lambda$ & weights of $\loss{pred}$, $\loss{hid}$, $\loss{roll}$, $\loss{dry}$, $\loss{sig}$ (1, 1, 0.5, 1, 0.02) \\
$w_{\mathrm{car}}$, $\delta_{\mathrm{dry}}$ & weight of the carry term inside $\loss{hid}$ (2); weight of slot presence inside $\loss{dry}$ (1) \\
$\gamma$, $\delta$, $\nu$, $\nu_{\mathrm{nce}}$, $w_{\mathrm{pval}}$ & weights of $\loss{IDM}$, $\loss{exist}$, $\loss{val}$, $\loss{nce}$ inside $\loss{val}$, $\loss{pval}$ (1, 0.5, 1, 0.5, 0.5) \\
$\mathrm{dist}(\dvec x,\dvec y)$ & squared distance averaged over dimensions, $\frac1d\|\dvec x-\dvec y\|^2$ \\
$\mathrm{CE}$, $\mathrm{BCE}$, $\sigma$ & cross-entropy, binary cross-entropy, logistic sigmoid \\
$\mathcal H_{\mathrm{chg}}$, $\mathcal H_{\mathrm{oth}}$, $\mathcal H_{\mathrm{car}}$ & tracked database slots whose value changed / did not change in the step / did not change and belong to a field that often changes \\
$\mathcal K^+$, $\mathcal K^-$ & keys present on the next page / keys absent from it: leaving keys, catalogue keys, the error dialog, random keys ($\loss{exist}$) \\
$\mathcal T$, $\mathcal T_{\mathrm{ptr}}$ & valid steps of the batch ($\loss{pred}$, $\loss{IDM}$); those whose action has a target slot \\
$\mathcal V$, $\mathcal C$ & sampled latents and their distinct values, used as candidates ($\loss{val}$) \\
$\mathcal B$, $\mathcal P_b$, $\mathcal C_p$ & list of non-empty slot classes, sampled predicted latents of class $b$, candidate values ($\loss{pval}$) \\
$R$, $\dvec b_r$; $L$, $\xi_\ell$ & SIGReg: $R=1{,}024$ random projection directions; $L=17$ knots on $[0,3]$ \\
\midrule
\notegroup{Dry run (\cref{sec:dryrun}, \cref{app:dryrun})}
$p^{\mathrm{el}}_k$, $p^{\mathrm{dlg}}_k$ & predicted probability that the target element of action $k$ is on the page / that an error dialog follows the action \\
$p^{\mathrm{ok}}_k$ & probability that action $k$ goes through, $p^{\mathrm{el}}_k(1-p^{\mathrm{dlg}}_k)$; the action is predicted to be rejected below 0.5 \\
$p^{\mathrm{goal}}$, $S$ & predicted probability of the goal values; score of a plan, $\sum_k\log p^{\mathrm{ok}}_k+\log p^{\mathrm{goal}}$ (each probability bounded below by $10^{-6}$, \cref{app:dryrun}) \\
$s(\hat{\dvec v},\hat{\dvec n};c)$ & match score of candidate value $c$, $\cos(\hat{\dvec v},e(c))/\tau-\|\hat{\dvec n}-\mathrm{num}(c)\|^2$ ($\tau=0.05$; \cref{eq:match}) \\
$e(c)$, $\mathrm{num}(c)$ & frozen Qwen3-Embedding-0.6B text embedding ($\real^E$, unit norm) and numeric features ($\real^F$) of value $c$ \\
\end{longtable}

\begin{longtable}{@{}>{\raggedright\arraybackslash}p{3.6cm} >{\raggedright\arraybackslash}p{9.6cm}@{}}
\caption{\textbf{Glossary.}}\label{tab:glossary}\\
\toprule
Term & Meaning \\
\midrule\endfirsthead
\toprule
Term & Meaning \\
\midrule\endhead
\bottomrule\endfoot
\notegroup{Models and training}
Action-conditioned world model & a model that predicts the next state of an environment from the current observation, the action and the history \\
JEPA & joint-embedding predictive architecture: encodes states into latents, predicts the latent of the next state, and is trained to match a target encoder's latents instead of generating observations \\
ERP-JEPA & the world model of this paper, trained with nine losses \\
Latent / embedding & a learned or frozen vector representing a state, slot or value \\
EMA target encoder & a slowly updated copy of an encoder whose outputs serve as stable training targets; not trained by gradients \\
Collapse & failure in which an encoder maps all inputs to the same vector, making predictions trivially correct \\
SIGReg & LeJEPA's anti-collapse regulariser, pushing latents towards an isotropic Gaussian \\
Value head & small network decoding a latent into a text embedding and numeric features \\
Value grounding / matching & losses requiring the value head to decode a slot's own value from its encoder latent / the true next value from a predicted latent \\
Inverse dynamics & predicting the action type and target slot from the latents of two consecutive pages \\
Slot presence & predicting whether a queried key exists on the next page \\
Checkpoint & a saved copy of the model weights; each run is used at the checkpoint chosen on the development split \\
Update & one optimiser step on a batch of 32 recordings \\
\midrule
\notegroup{Environments and data}
ERPNext & open-source ERP system used as the testbed \\
Document type & a kind of ERPNext record (e.g.\ Sales Order) \\
Slot & one page element (key, value, kind, flags) or one stored database fact (key, value) \\
Visible / hidden slot & a slot of the page, including the two panels / a database fact that is only a prediction target \\
Panel & slots added to every ERPNext page with the stock of the task's items per warehouse and the current values of the goal fields, read from the database \\
Slot flags & six binary flags per visible slot, e.g.\ editable, focused (\cref{app:recorded}) \\
Page token & a vector of width $d$ built from the route, route pattern and status indicator \\
Transition / step & one action with the page and database snapshots before and after it \\
Recording & one plan carried out on one task, saved step by step with its real outcome \\
Task / plan & a starting situation with a goal in words / a list of business steps (ERPNext) or tool calls (telecom) \\
Business step & one unit of a plan, such as \code{deliver}; a fixed script carries it out as several browser actions \\
A plan works & every step is accepted by the system and the records end as the task asks \\
Look pages & the pages opened before a plan starts; the only real pages a dry run reads \\
Rule task & a task on the site with six business rules that depend on the customer group \\
Train / development / test & training split; split for checkpoint selection and all settings; split for all reported results, scored once \\
\midrule
\notegroup{Dry run and experiments}
Dry run & ERP-JEPA's rehearsal of a whole plan from the look pages, on its own predicted pages \\
Verdict & result of a dry run: the first rejected step with its reason and message, or that all steps are accepted and whether the goal is met; on telecom, the predicted value of each of the ticket's checks \\
Catalogue & for a kind of action, the keys that followed it in training recordings; the candidates for the next predicted page \\
Plan pick & choosing the one working plan among five \\
Plan search & a fixed procedure that edits a plan and keeps the edits the dry run rates best \\
LLM alone & the language model without a dry run \\
Another task's pages & control in which ERP-JEPA rehearses from the look pages of a different task of the same type \\
Necessary condition & telecom search: a value of a phone or account element that accompanies a satisfied check in the training recordings \\
\end{longtable}

\section{Reproducibility and compute}
\label{app:repro}

\paragraph{Dataset, code and licences.} Together with this paper we release:
\begin{itemize}[leftmargin=1.4em,itemsep=0pt,topsep=2pt]
\item the ERP-56k dataset, under CC-BY-4.0:\\\url{https://huggingface.co/datasets/Runtimelabs/ERP-56k};
\item the ERP-JEPA code, under MIT:\\\url{https://github.com/RuntimeAgentlabs/ERP-JEPA}.
\end{itemize}
The dataset contains every recording of both environments (the task, the plan, every action with the page and the hidden state before and after it, and the real outcome) and one task file per split; its card documents every file and field. The code covers the conversion of recordings into model inputs, the model, training, the dry run and the three experiments in both environments, with the commands to run them.

\paragraph{Existing assets.} ERPNext is licensed under GPL-3.0 and the Frappe framework under MIT \cite{frappe}; the dataset contains recorded pages and database values of our own deployment, with interface text of the software, and no source code of either. ERPNext and Frappe are trademarks of Frappe Technologies; ERP-56k is not affiliated with or endorsed by Frappe. $\tau^2$-bench \cite{tau2bench2025} is released under the MIT licence; we use its telecom domain unmodified at commit \code{9daa383}, and the telecom recordings carry its licence notice. Qwen3-Embedding-0.6B \cite{qwen3embedding2025} and Qwen3.5-2B \cite{qwen35_2026} are released under Apache-2.0 and are used unmodified.

\paragraph{What can be re-run.} Everything on telecom can be re-run from the release, because the simulator is public. On ERPNext, training, the dry runs, plan pick, the rule tasks and the plan search can be re-run from the released recordings; carrying out the final plans of the search needs a live ERPNext site set to each task's starting situation.

\paragraph{Runs and selection.} ERP-JEPA was trained three times per environment with different random seeds under identical settings (\cref{app:hyperparams}). The checkpoint of each run was selected on the development split (\cref{sec:training}); prompts, search settings and all other choices were also fixed there. Each test split was scored once.

\paragraph{Compute.} All models were trained on a single NVIDIA RTX PRO 6000 Blackwell Server Edition GPU (96\,GB), three runs side by side; a run took about 4.3 hours on ERPNext and 2.1 hours on telecom. Qwen3.5-2B was served on the same GPU. Encoding the strings of a corpus with the frozen Qwen3-Embedding-0.6B is done once and cached.

\section{Data collection and data format}
\label{app:data}
\label{app:data-details}

\subsection{ERPNext: environment, tasks and recording}

All ERPNext data come from a self-hosted ERPNext 15.128 installation (Frappe framework 15.130) with one fictitious company and synthetic items, customers and suppliers. Every plan is carried out and recorded by a script (some of the plans were written by a language model, see below): the script drives a browser, and around every action it waits for the page to settle, records the page and a snapshot of the tracked database fields read through ERPNext's API, performs the action, and records both again. Every recording starts from a restored database into which the task's starting situation (order, stock per warehouse, payments) has been written.

\paragraph{Plans.} A plan is a list of business steps of nine types, such as \code{submit_order}, \code{transfer}, \code{deliver} and \code{invoice}. A fixed script per type carries a step out in the browser, for example \code{deliver}: open the order, Create $\to$ Delivery Note, set the quantity and the warehouse if given, save, submit and confirm. Besides plans that work and plans that fail for a task, the training split contains short plans in pairs that differ in one quantity (one accepted, one rejected), and plans written by a language model for training tasks, which have the mistakes such plans typically have (steps in the wrong order, repeated steps).

\paragraph{The six rules of the rule tasks.} The rules are installed on the site with ERPNext's own scripting feature and are enforced by the system when a document is submitted (\cref{tab:rules}). A plan that breaks one is rejected with an error message.

\begin{table}[H]
\centering\small
\caption{\textbf{The six site rules,} by customer group.}
\label{tab:rules}
\vspace{4pt}
\begin{tabularx}{\textwidth}{@{}l>{\raggedright\arraybackslash}X>{\raggedright\arraybackslash}X@{}}
\toprule
\textbf{Customer group} & Rule 1 & Rule 2 \\
\midrule
\textbf{Government} & goods leave from Finished Goods only & invoice only after the order is delivered in full \\
\textbf{Individual} & invoice in full before goods leave & the order ships complete, in one delivery \\
\textbf{Non Profit} & goods leave from Stores only & at most 8 units of an item per delivery \\
\bottomrule
\end{tabularx}
\end{table}

\subsection{Telecom: tasks and recording}

We use all 2,285 tasks of the telecom domain of $\tau^2$-bench at commit \code{9daa383}, in solo mode, with the simulator unmodified. A tool call is recorded as one button press; arguments from a closed set are part of the button. A plan works when every check of the task holds at the end.

\paragraph{Candidate plans.} The benchmark gives one reference plan per task. In a plan-pick task, the one working plan is the task's reference plan and each of the four wrong plans is the reference plan of another task of the same ticket type with a similar set of faults (differing in one or two), which fails on this task. All five are written with shuffled step order and up to two steps that change nothing, so that the working plan cannot be recognised by its form. The training split also holds reference plans with steps removed, added or changed, random lists of tool calls, and plans written by a language model.

\paragraph{Split.} Tasks are grouped by their set of faults; a group goes whole into one split, so no set of faults occurs in two splits. The 40 test tasks of the benchmark's own split are in the test split.

\subsection{What is recorded at each step}
\label{app:recorded}

A transition (step) is one JSON line holding the page before and after the action, the action, the database snapshot before and after, and metadata of the recording.
\begin{itemize}[leftmargin=1.4em,itemsep=1pt]\raggedright
\item \textbf{Page:} its route, its route pattern with record names removed (e.g.\ \code{/app/sales-order/:record}), a page record (document type, status indicator such as Draft or Submitted, dialog text, focused field) and a list of \emph{visible slots}. A visible slot has a \textbf{key} (a stable name such as \code{field:customer_type} or \code{button:Save}), a \textbf{value} (normalised text, with its number when numeric), a \textbf{kind} (field, button, tab, list row, list header, filter, search result, dialog, sidebar or other) and six binary \textbf{flags} (editable, enabled, in viewport, focused, empty, checkbox).
\item \textbf{Action:} a type, the key of its target slot if any, and a text (typed text, key name or route).
\item \textbf{Hidden slots:} database facts read through the API, with keys such as \code{doc:} (a field of a stored document, e.g.\ \code{doc:Sales Order:status}), \code{inv:} (stock quantity or value of an item in a warehouse) and \code{ledger:} (number of accounting or stock ledger entries of a record). Hidden-slot flags mark keys that are loss-eligible (1), changed (2) or new (4); they are computed automatically by comparing the two snapshots.
\end{itemize}

\section{Architecture and the dry run}
\label{app:arch}

\begin{figure}[h!]
\centering
\begin{tikzpicture}[x=1cm,y=1cm,
  box/.style={figmod=#1,text width=2.4cm,minimum height=1.0cm,font={\sffamily\footnotesize\hyphenpenalty=10000\exhyphenpenalty=10000}},
  io/.style={font=\sffamily\footnotesize,align=center,text=black!80,inner sep=1pt,text width=1.8cm},
  lab/.style={font=\sffamily\footnotesize,text=black!65,inner sep=1.5pt}]
  \node[io] (pg)   at (0.9,6.3) {visible page\\$\text{page}_t$ ($N$ slots)};
  \node[io] (act)  at (0.9,4.3) {action $u_t$};
  \node[io] (keys) at (0.9,2.3) {query keys:\\next-page slots, database keys\\(no values)};
  \node[box=colEnc] (tok)  at (3.35,6.3) {{\flameicon}\,\textbf{Slot tokenizer}\\text emb.\ + numeric};
  \node[box=colEnc] (encp) at (6.9,6.3) {{\flameicon}\,\textbf{Page encoder}\\$\mathrm{Enc}_p$, 4 layers};
  \node[box=colEnc] (enca) at (3.35,4.3) {{\flameicon}\,\textbf{Action encoder}\\$\mathrm{Enc}_a$: type, pointer, text};
  \node[box=colMem] (mem)  at (6.9,4.3) {{\flameicon}\,\textbf{Gated memory}\\$\mathbf M_t$: $M$ tokens};
  \node[box=colEnc] (qtok) at (3.35,2.3) {\textbf{Query tokens}\\key only, value unknown};
  \node[box=colPred,text width=2.1cm,minimum height=5.0cm] (pred) at (9.9,4.3)
    {{\flameicon}\,\textbf{Predictor}\\$\mathrm{Pred}$, 6 layers\\[5pt]context:\\$\dvec z^p_t,\dvec z^s_t,\mathbf M_t,\dvec a_t$\\[5pt]queries $\mathcal Q$ attend only to the context};
  \draw[black!30,rounded corners=3pt,line width=0.4pt] (11.4,1.3) rectangle (13.9,6.95);
  \node[box=colPred,text width=1.8cm] (outp) at (12.55,6.3) {predicted page\\$\hat{\dvec z}^p,\hat{\dvec z}^s$};
  \node[box=colPred,text width=1.8cm] (outh) at (12.55,4.9) {predicted database latents $\hat{\dvec h}$};
  \node[box=colPred,text width=1.8cm] (pres) at (12.55,3.5) {presence logit per query};
  \node[box=colVal,text width=1.8cm]  (vh)   at (12.55,2.05) {{\flameicon}\,\textbf{Value head}\\$g_v,g_n$};
  \node[io] (nxt) at (0.9,-1.25) {true next page and database values};
  \node[box=colTarget,dash pattern=on 2pt off 1.5pt,text width=3.4cm] (tgt) at (5.3,-0.2)
    {\textbf{Target encoders} $\overline{\mathrm{Enc}}_p,\overline{\mathrm{Enc}}_h$\\EMA copies, no gradient};
  \node[box=colEnc,text width=3.4cm] (ench) at (5.3,-2.25)
    {{\flameicon}\,\textbf{Hidden encoder} $\mathrm{Enc}_h$\\one database slot at a time};
  \node[io,text width=1.5cm] (tl) at (9.2,-0.2) {targets\\$\bar{\dvec z}^p,\bar{\dvec z}^s,\bar{\dvec h}$};
  \node[box=colLoss,text width=2.05cm,minimum height=3.5cm,align=left] (loss) at (12.55,-1.25)
    {\textbf{Losses}\\[2pt]prediction:\\$\loss{pred},\loss{hid},$\\$\loss{roll},\loss{dry}$\\[1pt]regulariser: $\loss{sig}$\\[1pt]value: $\loss{val},\loss{pval}$\\[1pt]auxiliary:\\$\loss{IDM},\loss{exist}$};
  \draw[figarr=colInput] (pg) -- (tok);
  \draw[figarr=colEnc]   (tok) -- (encp);
  \draw[figarr=colInput] (act) -- (enca);
  \draw[figarr=colInput] (keys) -- (qtok);
  \draw[figarr=colEnc]   (encp.east) -- (encp.east -| pred.west);
  \draw[figarr=colEnc]   (encp.south) -- node[right,lab] {$\dvec z^p_t,\dvec z^s_t$} (mem.north);
  \draw[figarr=colEnc]   ([xshift=-0.8cm]encp.south) -- ++(0,-0.5) -| ([xshift=0.7cm]enca.north);
  \node[lab,anchor=south] at (5.0,5.3) {pointer: $\dvec z^s_t$};
  \draw[figarr=colEnc]   (enca.east) -- node[above,lab] {$\dvec a_{t-1}$} node[below,lab] {delay} (mem.west);
  \draw[figarr=colEnc]   ([xshift=-0.6cm]enca.south) -- ++(0,-0.45) -| ([xshift=-0.3cm]pred.west |- 0,3.35) -- node[above,lab,pos=0.2] {} (pred.west |- 0,3.35);
  \node[lab,anchor=south] at (8.25,3.35) {$\dvec a_t$};
  \draw[figarr=colMem]   (mem.east) -- (mem.east -| pred.west);
  \draw[figarr=colEnc]   (qtok.east) -- (qtok.east -| pred.west);
  \draw[figarr=colPred]  (pred.east |- outp) -- (outp.west);
  \draw[figarr=colPred]  (pred.east |- outh) -- (outh.west);
  \draw[figarr=colPred]  (pred.east |- pres) -- (pres.west);
  \draw[figarr=colVal]   (outp.east) -- ++(0.18,0) |- (vh.east);
  \draw[draw=colVal!75!black,line width=0.8pt] (outh.east) -- ++(0.18,0);
  \draw[figarr=colPred]  (12.55,1.3) -- (loss.north);
  \draw[figarr=colTarget] (nxt.east) -- ++(0.35,0) |- (tgt.west);
  \draw[figarr=colTarget] (nxt.east) -- ++(0.35,0) |- (ench.west);
  \draw[figarr=colTarget] (tgt) -- (tl);
  \draw[figarr=colTarget] (tl.east) -- (tl.east -| loss.west);
  \draw[figarr=colEnc]   (ench.east) -- node[above,lab] {latents of the true values} (ench.east -| loss.west);
\end{tikzpicture}
\caption{\textbf{ERP-JEPA architecture.} The action encoder points at its target slot through the page encoder's slot latents. The memory receives the previous action $\dvec a_{t-1}$ and the predictor the current action $\dvec a_t$. The value head decodes predicted latents. The hidden encoder $\mathrm{Enc}_h$ is used in training only; the inverse-dynamics head is drawn in \cref{fig:training}. Flame: trained by gradient. Dashed: EMA copies, no gradient.}
\label{fig:arch-erp-jepa}
\end{figure}
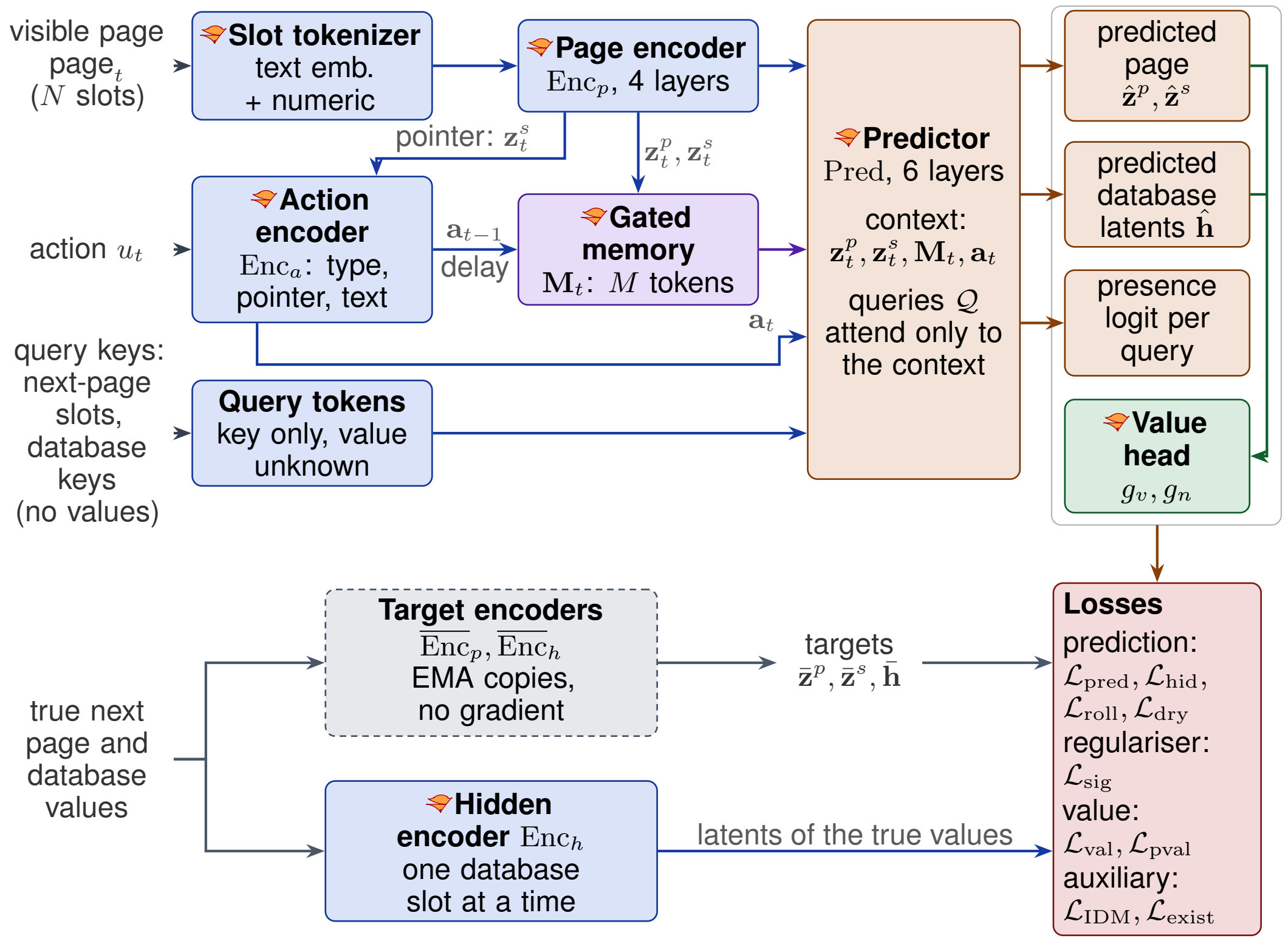

This appendix gives the architecture details that \cref{sec:architectures} leaves out (\cref{fig:arch-erp-jepa}), then the dry run in detail. Symbols follow \cref{tab:notation}.

\subsection{Components}

\paragraph{Tokenizer.} All strings (keys, values, routes, action texts) are embedded once with frozen Qwen3-Embedding-0.6B ($\real^E$). The numeric channel ($\real^F$) of a value $x$ holds an is-number flag, the sign, the magnitude $\log_{10}\max(|x|,10^{-4})$ clipped to $[-4,12]$ and divided by 6, the number of decimals (at most 6, divided by 6), and sine/cosine at 16 log-spaced periods from 0.01 to $10^6$. Zero therefore has sign 0 and the smallest magnitude, and a string that is not a number has all 36 features equal to 0. A hidden slot uses the field part and the record name of its key as two text embeddings in place of the key and flags. Empty values and query values use learned ``empty'' and ``unknown'' vectors. One tokenizer is shared by page slots, database slots and queries.

\paragraph{Encoders and memory.} The hidden encoder $\mathrm{Enc}_h$ is the tokenizer followed by two residual MLP blocks (LayerNorm \cite{layernorm2016}, $d\to4d$, GELU \cite{gelu2016}, $4d\to d$) and encodes each database slot on its own, with no attention across slots; it only provides targets, and is trained by SIGReg on hidden latents and by $\loss{val}$. The action encoder embeds the action type (7 types plus a ``no previous action'' entry), the latent of the target slot in $\dvec z^s_t$, and the embedding and numeric features of the action text. The memory starts each recording or dry run from a learned state; at each step it adds the previous action latent, reads the page latents by attention, passes the result through an MLP to a candidate state, and updates through a learned gate:
\begin{equation}
\boldsymbol\zeta=\sigma\bigl(\mathrm{Linear}([\mathbf M_{t-1},\text{candidate}])\bigr),\qquad \mathbf M_t=(1-\boldsymbol\zeta)\odot\mathbf M_{t-1}+\boldsymbol\zeta\odot\text{candidate}.
\end{equation}

\paragraph{Predictor.} The context ($1+N+M+1$ tokens) attends to itself; each query attends only to the context. Let $q_i$ be the predictor's output at query $i$. A query for a next-page slot that already exists outputs a residual on the matched current latent, $\hat{\dvec z}^s_i=\rho_i\,\dvec z^s_{t,\mathrm{match}(i)}+\mathrm{head}_v(q_i)$, with keep gate $\rho_i=\sigma(\mathrm{Linear}(q_i))$ initialised open (bias 4); a database query outputs $\hat{\dvec h}_j=\mathrm{head}_h(q_j)$. The value encoding of the action text is added to every query (zero-initialised), so a query for an edited field can copy the typed text. A presence head gives one logit per queried key, and the value head is an MLP $d\to2d\to E$ plus a linear layer $d\to F$.

\paragraph{Targets and parameters.} The EMA copies of the tokenizer, page encoder and hidden encoder are updated as $\bar\theta\leftarrow m_k\bar\theta+(1-m_k)\theta$, with $m_k$ rising from 0.996 to 1 over the schedule length $K$ (\cref{tab:notation}). The 19,662,894 trainable parameters cover the tokenizer, the three encoders, memory, predictor, and the inverse-dynamics, presence and value heads; the frozen embedding table and the EMA copies are excluded. The inverse-dynamics head $f_{\mathrm{IDM}}$ predicts the action type and target slot from the two page latents and the mean and mean-absolute differences of matched slot latents; it is used only in training.

\subsection{The dry run in detail}
\label{sec:inference}
\label{app:dryrun}

The trained model is frozen and nothing is trained on top of it. A dry run takes the recorded look pages of one task and one plan, and proceeds as follows.

\paragraph{From business steps to actions.} Each business step is expanded by the fixed script of its step type into browser actions (on telecom, one action per tool call). An action has a type, a target key, a typed text, and a \emph{signature}: the step type, the action type, the target key and the position of the action within the step.

\paragraph{Predicted pages.} The look pages are encoded by $\mathrm{Enc}_p$ and the memory is run over them. For every later action, the predictor is queried with a set of candidate keys: the keys of the current (predicted) page, the \emph{catalogue} of the action's signature (keys that followed an action of that signature in the training split), and the key of an error dialog. A candidate is kept when its presence logit is positive; the kept keys (at most 192) with their predicted latents form the next page, which is fed to the predictor and the memory exactly as an encoded page would be. The only database values the model reads are the two panels on the real look pages; hidden database slots are never an input, and nothing is read from the database once the rehearsal has started. The state of the rehearsal lives in the page latents, including the predicted panels (\cref{sec:architectures}), and in the memory.

\paragraph{Rejected step.} Let $p^{\mathrm{el}}_k$ be the sigmoid of the presence logit of the target of action $k$ on the page it acts on (taken from the real page for the first action, 1 when the action has no target), and $p^{\mathrm{dlg}}_k$ the predicted presence of the error dialog after it. Then
\begin{equation}
p^{\mathrm{ok}}_k=p^{\mathrm{el}}_k\,(1-p^{\mathrm{dlg}}_k).
\end{equation}
The first action with $p^{\mathrm{ok}}_k<0.5$ is the rejected step of the verdict; the reason is \emph{element missing} if $p^{\mathrm{el}}_k<0.5$ and \emph{error dialog} otherwise. For a dialog, the predicted latent of the dialog slot is decoded by the value head into a text embedding $\hat{\dvec v}$ and numeric features $\hat{\dvec n}$, and every distinct error text $c$ of the training recordings is scored by
\begin{equation}
s(\hat{\dvec v},\hat{\dvec n};c)=\frac{\cos(\hat{\dvec v},e(c))}{\tau}-\|\hat{\dvec n}-\mathrm{num}(c)\|^2,\qquad \tau=0.05,
\label{eq:match}
\end{equation}
with $e(c)$ the frozen text embedding and $\mathrm{num}(c)$ the numeric features of $c$. The best-scoring text is reported with record names replaced by those of the task. A number in it is kept only when every training message of that wording carries the same number (a fixed limit of the system); other quantities are left open, because the text is chosen among messages of other tasks.

\paragraph{Goal.} Every goal field is read out on the last predicted page; the verdict reports it when no action is rejected. The predicted latent of the field is scored against the value the task asks for and up to 399 values of that field from the training split (by \cref{eq:match}, or by the negative squared distance between latents). The goal is predicted to be met when the value asked for is the best candidate for every goal field.

\paragraph{Score.} For the score, the rehearsal is carried through to the last action of the plan also when an earlier action is rejected, so that every plan has a value for each term. With $p^{\mathrm{goal}}$ the product over goal fields of the weight given to the goal value (a softmax, with temperature 1, over the candidates' scores), the score of a plan is
\begin{equation}
S=\sum_k \log\max(p^{\mathrm{ok}}_k,10^{-6})+\log\max(p^{\mathrm{goal}},10^{-6}).
\end{equation}
The sum runs over all actions of the plan. $p^{\mathrm{ok}}_k$ and $p^{\mathrm{goal}}$ are outputs of the model used as scores. $S$ is used to rank plans in the search and is never shown to the language model.

\paragraph{Telecom.} Tool calls of the telecom simulator are not refused through a dialog, so a rehearsal there always runs to the end of the plan, and the verdict is the predicted value of each of the ticket's checks on the last page; the ticket is predicted to be resolved when every check has the value it needs. Calls that only read state are dropped from a plan before the rehearsal.

\paragraph{Reading the rehearsed state (\cref{tab:rehearse}, top).} The horizon $h$ counts the actions of a plan from its first action; a recorded plan is scored at $h$ when it has at least $h$ actions, and the look pages remain the only real pages read. \emph{Slots on the page}: the keys of the predicted page are compared with the keys of the recorded page, and the F1 is taken over all plans together. \emph{Panel values}: the predicted latent of each panel slot is scored by \cref{eq:match} against up to 400 values seen for such slots in the training split and the slot's value on the look pages; the best candidate is the predicted value, and a panel slot missing from the predicted page counts as wrong. \emph{Hidden slots}: for the database records that exist at the start, the predictor is queried with the keys of their status fields and of the stock quantities; each predicted latent is compared, by squared distance, with the target encoder's latents of up to 400 values of that field from the training split and the field's value at the start. A value is exact when the chosen candidate equals the recorded value.

\section{Losses and training details}
\label{app:losses}
\label{app:training}

\paragraph{Common definitions.} All losses below are computed on one training batch and use only valid data:
\begin{itemize}[leftmargin=1.4em,itemsep=1pt,topsep=2pt]
\item \emph{Valid visible target}: a next-page slot that is a real (not padded) slot and is marked as a visible-loss target; other slots are excluded from the visible losses.
\item \emph{Loss-eligible hidden slot}: a tracked database slot whose loss flag (flag value 1 in the hidden-slot flags, \cref{app:recorded}) is set; other hidden slots are excluded from the hidden losses.
\item \emph{Online latent}: an output of the encoder being trained ($\mathrm{Enc}_p$ or $\mathrm{Enc}_h$). \emph{Target latent} (bar, e.g.\ $\bar{\dvec z}$): the output of the EMA target copy ($\overline{\mathrm{Enc}}_p$, $\overline{\mathrm{Enc}}_h$) on the \emph{true} next page or database snapshot; no gradient flows through it. \emph{Predicted latent} (hat, e.g.\ $\hat{\dvec z}$): the output of the predictor $\mathrm{Pred}$.
\item $\mathrm{dist}(\dvec x,\dvec y)=\frac1d\|\dvec x-\dvec y\|^2$ for $\dvec x,\dvec y\in\real^d$: squared error averaged over the $d=256$ dimensions.
\item $\mathrm{CE}(\dvec o,y)=-\log\bigl(e^{o_y}/\sum_k e^{o_k}\bigr)$: cross-entropy of a logit vector $\dvec o$ with correct index $y$. $\mathrm{BCE}(o,y)=-[y\log\sigma(o)+(1-y)\log(1-\sigma(o))]$: binary cross-entropy of one logit $o$ with label $y\in\{0,1\}$, where $\sigma$ is the logistic sigmoid.
\item $|\mathcal X|$ is the number of elements of a set $\mathcal X$; an average over an empty set is taken as 0.
\end{itemize}
Width $d$, embedding size $E$ and numeric-feature size $F$ are given in \cref{tab:hparams}; all symbols are also collected in \cref{tab:notation}.

\paragraph{Next-page prediction $\loss{pred}$.} This loss asks the predicted latents of the next page to match the target latents of the true next page:
\begin{equation}
\resizebox{0.93\linewidth}{!}{$\displaystyle \loss{pred}=\frac14\left(\frac{1}{|\mathcal S_0|}\sum_{i\in \mathcal S_0}\mathrm{dist}(\hat{\dvec z}^s_i,\bar{\dvec z}^s_i)+\frac{1}{|\mathcal S_1|}\sum_{i\in \mathcal S_1}\mathrm{dist}(\hat{\dvec z}^s_i,\bar{\dvec z}^s_i)+\frac{1}{|\mathcal S_2|}\sum_{i\in \mathcal S_2}\mathrm{dist}(\hat{\dvec z}^s_i,\bar{\dvec z}^s_i)+\frac{1}{|\mathcal T|}\sum_{t\in \mathcal T}\mathrm{dist}(\hat{\dvec z}^p_t,\bar{\dvec z}^p_t)\right),$}
\label{eq:lpred}
\end{equation}
where
\begin{itemize}[leftmargin=1.4em,itemsep=1pt,topsep=2pt]
\item $i$ indexes a visible slot of a next page in the batch, and its \emph{change class} $c_i\in\{0,1,2\}$ compares it with the current page: 0 = same key and same value, 1 = same key with a changed value, 2 = new key;
\item $\mathcal S_c$ ($c=0,1,2$) is the set of valid visible targets of change class $c$, and $\mathcal T$ is the set of valid steps $t$ (one next-page token each);
\item $\hat{\dvec z}^s_i\in\real^d$ is the predicted latent of slot $i$, and $\bar{\dvec z}^s_i\in\real^d$ is the target latent of the same slot in the true next page;
\item $\hat{\dvec z}^p_t\in\real^d$ and $\bar{\dvec z}^p_t\in\real^d$ are the predicted and target page-token latents of the page after step $t$.
\end{itemize}
Each class is averaged separately so that the many unchanged slots do not dominate. The factor $\frac14$ is fixed: an empty class contributes 0 and is not removed from the denominator. The keys \code{field:viewport.scrollY} and \code{field:seconds} never enter $\loss{pred}$.

\paragraph{Hidden-state prediction $\loss{hid}$.} This loss asks the predicted database latents to match the target latents of the true database after the step:
\begin{equation}
\loss{hid}=\frac12\left(\frac{1}{|\mathcal H_{\mathrm{chg}}|}\sum_{j\in \mathcal H_{\mathrm{chg}}}\mathrm{dist}(\hat{\dvec h}_j,\bar{\dvec h}_j)+\frac{1}{|\mathcal H_{\mathrm{oth}}|}\sum_{j\in \mathcal H_{\mathrm{oth}}}\mathrm{dist}(\hat{\dvec h}_j,\bar{\dvec h}_j)\right),
\label{eq:lhid}
\end{equation}
where
\begin{itemize}[leftmargin=1.4em,itemsep=1pt,topsep=2pt]
\item $j$ indexes a loss-eligible hidden (database) slot of a valid step in the batch;
\item $\mathcal H_{\mathrm{chg}}$ is the set of those slots whose value changed in the step, and $\mathcal H_{\mathrm{oth}}$ the set of those whose value did not change;
\item $\hat{\dvec h}_j\in\real^d$ is the predictor's latent for the key of slot $j$ (the predictor sees only the key, never the value);
\item $\bar{\dvec h}_j=\overline{\mathrm{Enc}}_h(\text{key}_j,v_{j,\text{next}})\in\real^d$ is the target latent of the slot's key together with its true value $v_{j,\text{next}}$ after the step.
\end{itemize}

A third term is added for values that must be carried. Let $\mathcal H_{\mathrm{car}}\subseteq\mathcal H_{\mathrm{oth}}$ be the loss-eligible slots that did not change in the step and whose field is \emph{dynamic}, meaning that it changed at least 30 times in the training split (for example the stock of an item in a warehouse). Then
\begin{equation}
\loss{hid}\;\leftarrow\;\loss{hid}+\frac{w_{\mathrm{car}}}{2}\,\frac{1}{|\mathcal H_{\mathrm{car}}|}\sum_{j\in \mathcal H_{\mathrm{car}}}\mathrm{dist}(\hat{\dvec h}_j,\bar{\dvec h}_j),\qquad w_{\mathrm{car}}=2.
\label{eq:lcarry}
\end{equation} Of the database slots of a step, at most 96 are queried in training (192 on the development split); changed slots are taken first, then dynamic ones, then a random choice of the others.

\paragraph{Multi-step rollout $\loss{roll}$ (horizon 3).} This loss trains the model to keep predicting when it must use its own predictions instead of real observations. In every batch, 96 \emph{chains} are sampled; a chain is a start step $t_0$ followed by two more consecutive steps, and it stays within the actions read from one recording. Horizon 1 (predicting the outcome of step $t_0$ from the true context) is already trained by $\loss{pred}$ and $\loss{hid}$; its predicted latents are then fed forward. At horizon $\kappa=2,3$ the memory is updated from the \emph{predicted} page latents, the action of step $t_0+\kappa-1$ is encoded with its pointer taken from predicted slot latents, and the outcome of step $t_0+\kappa-1$ (page $t_0+\kappa$ and its database snapshot) is predicted from predictions only:
\begin{equation}
\loss{roll}=\frac{1}{2}\sum_{\kappa=2}^{3}\left(\loss{pred}^{(\kappa)}+\alpha\,\loss{hid}^{(\kappa)}\right),
\label{eq:lroll}
\end{equation}
where
\begin{itemize}[leftmargin=1.4em,itemsep=1pt,topsep=2pt]
\item $\loss{pred}^{(\kappa)}$ and $\loss{hid}^{(\kappa)}$ are \cref{eq:lpred,eq:lhid} computed on the horizon-$\kappa$ predictions of all 96 chains pooled, against the target latents of the true page and database snapshot at that horizon; $\loss{hid}^{(\kappa)}$ is used here without the carry term of \cref{eq:lcarry};
\item $\alpha$ is the same hidden-state weight as in the total loss (\cref{eq:total}), so the hidden part of the rollout carries weight $\beta\alpha$ overall.
\end{itemize}

\paragraph{Dry-run loss $\loss{dry}$.} The rollout above covers three steps from a real page; a dry run covers a whole plan from the look pages. $\loss{dry}$ trains this case. For a recording with $n$ look pages, the first page after the look pages is predicted from the real last look page as usual. From there on, every action $k$ is predicted from the model's \emph{own} predicted page and slot latents of the previous action (detached, so that gradients do not flow back through the fed pages), with the memory updated from those predictions and the action's pointer taken from predicted slot latents. Which keys exist on each page is taken from the recording; values never enter. With $\mathcal A$ the actions predicted in this way,
\begin{equation}
\loss{dry}=\frac{1}{|\mathcal A|}\sum_{k\in\mathcal A}\Bigl(\loss{pred}^{[k]}+\alpha\,\loss{hid}^{[k]}+\delta_{\mathrm{dry}}\,\loss{exist}^{[k]}\Bigr),\qquad \delta_{\mathrm{dry}}=1,
\label{eq:ldry}
\end{equation}
where the three terms are \cref{eq:lpred}, \cref{eq:lhid} with \cref{eq:lcarry}, and \cref{eq:lexist}, computed on the predictions for action $k$ against the target latents of the real page and database after it.

\paragraph{Anti-collapse term SIGReg $\loss{sig}$.} SIGReg \cite{lejepa2025} pushes a cloud of latents towards an isotropic Gaussian distribution, which stops the encoder from mapping every input to the same vector (collapse). It projects the latents onto random directions and, for each direction, compares the empirical characteristic function of the projected values with that of a standard normal (the Epps--Pulley test):
\begin{equation}
\resizebox{0.93\linewidth}{!}{$\displaystyle \mathrm{SIGReg}(\{\dvec x_i\})=\min(n,512)\,\frac{1}{R}\sum_{r=1}^{R}\sum_{\ell=1}^{L}\omega_\ell\,\varphi(\xi_\ell)\left[\left(\frac1n\sum_{i=1}^{n}\cos(\xi_\ell y_{ir})-\varphi(\xi_\ell)\right)^{2}+\left(\frac1n\sum_{i=1}^{n}\sin(\xi_\ell y_{ir})\right)^{2}\right],$}
\label{eq:sigreg}
\end{equation}
where
\begin{itemize}[leftmargin=1.4em,itemsep=1pt,topsep=2pt]
\item $\dvec x_1,\dots,\dvec x_n\in\real^d$ are the latents of one group (at most 2,048 sampled), and $\min(n,512)$ scales the statistic with the sample size, capped at 512;
\item $\dvec b_r\in\real^d$, $r=1,\dots,R$ with $R=1{,}024$, are random unit directions, and $y_{ir}=\dvec b_r^\top\dvec x_i$ is the projection of latent $i$ on direction $r$;
\item $\xi_\ell=3(\ell-1)/16$, $\ell=1,\dots,L$ with $L=17$, are equally spaced evaluation points (knots) on $[0,3]$;
\item $\varphi(\xi)=e^{-\xi^2/2}$ is the characteristic function of the standard normal; the two averages in brackets are the real (cosine) and imaginary (sine) parts of the empirical characteristic function of the projections, so the bracket is zero when the projections look standard normal;
\item $\omega_\ell$ are integration weights: $\Delta\xi=3/16$ at the two ends and $2\Delta\xi$ inside, i.e.\ the trapezoid rule doubled, because the integrand is symmetric and the integral over $[-3,3]$ is computed on $[0,3]$ only, as in LeJEPA.
\end{itemize}
$\loss{sig}$ is the average of SIGReg over three groups of online latents: visible slot latents $\dvec z^s$ (2,048 sampled), page-token latents $\dvec z^p$ (2,048), and hidden-encoder latents $\dvec h$ (2,048; this group is used only when more than 64 are available).

\paragraph{Inverse dynamics $\loss{IDM}$.} This loss asks a small head to recover the action from the latents of the pages before and after it:
\begin{equation}
\loss{IDM}=\frac{1}{|\mathcal T|}\sum_{t\in \mathcal T}\mathrm{CE}\!\left(\dvec o^{\mathrm{type}}_t,y^{\mathrm{type}}_t\right)+\frac{1}{|\mathcal T_{\mathrm{ptr}}|}\sum_{t\in \mathcal T_{\mathrm{ptr}}}\mathrm{CE}\!\left(\dvec o^{\mathrm{ptr}}_t,y^{\mathrm{ptr}}_t\right),
\label{eq:lidm}
\end{equation}
where
\begin{itemize}[leftmargin=1.4em,itemsep=1pt,topsep=2pt]
\item $\mathcal T$ is the set of valid steps, and $\mathcal T_{\mathrm{ptr}}\subseteq\mathcal T$ those whose action has a target slot;
\item $\dvec z^p_t,\dvec z^p_{t+1}$ are the online page-token latents of the pages before and after step $t$, and $\dvec z^s_{t,i}$ the online latent of slot $i$ of the page before;
\item $\Delta_t$ is the mean, over keys present on both pages, of the slot-latent difference (after minus before, same key), and $\Delta^{\mathrm{abs}}_t$ the mean of its absolute value;
\item $\dvec o^{\mathrm{type}}_t=f^{\mathrm{type}}_{\mathrm{IDM}}(\dvec z^p_t,\dvec z^p_{t+1},\Delta_t,\Delta^{\mathrm{abs}}_t)\in\real^{7}$ are the action-type logits, and $y^{\mathrm{type}}_t$ is the true action type (one of 7);
\item $\dvec o^{\mathrm{ptr}}_t\in\real^{N}$ holds one pointer logit per slot $i$ of the page before, computed by $f^{\mathrm{ptr}}_{\mathrm{IDM}}$ from $\dvec z^s_{t,i}$, the after-page latent of the same key, $\dvec z^p_t$ and $\dvec z^p_{t+1}$; $y^{\mathrm{ptr}}_t$ is the index of the slot the action targeted.
\end{itemize}

\paragraph{Slot presence $\loss{exist}$.} This loss asks the presence head to tell which keys will be on the next page:
\begin{equation}
\loss{exist}=\frac12\left(\frac{\sum_{i\in \mathcal K^+}w^{\mathrm{pr}}_i\,\mathrm{BCE}(o_i,1)}{\sum_{i\in \mathcal K^+}w^{\mathrm{pr}}_i}+\frac{\sum_{i\in \mathcal K^-}w^{\mathrm{pr}}_i\,\mathrm{BCE}(o_i,0)}{\sum_{i\in \mathcal K^-}w^{\mathrm{pr}}_i}\right),
\label{eq:lexist}
\end{equation}
where
\begin{itemize}[leftmargin=1.4em,itemsep=1pt,topsep=2pt]
\item $\mathcal K^+$ (positive queries) are, pooled over the valid steps of the batch, the keys present on the next page;
\item $\mathcal K^-$ (negative queries) are keys that are not on the next page: up to 24 keys that leave the page in the step; up to 64 keys from the \emph{catalogue} of the action (keys that followed the same kind of action elsewhere in training, \cref{app:dryrun}); the key of the error dialog after every step that no dialog follows; for a recording that stopped because an element was missing, that element; and 8 random keys taken from other pages;
\item $o_i\in\real$ is the presence head's logit that query key $i$ exists on the next page;
\item $w^{\mathrm{pr}}_i$ is the weight of query $i$: 11 for a key that follows its kind of action in some cases and not in others (between 3\% and 97\% of the training occurrences) and for the missing element of a recording that stopped, and 1 otherwise. Each of the two averages is normalised by the sum of its weights.
\end{itemize}

\paragraph{Value grounding $\loss{val}$.} This loss forces the encoder latents to keep each slot's value recoverable. Up to 12,000 page-slot latents and 12,000 hidden-encoder latents are sampled from the online encoder outputs (not from predictions):
\begin{equation}
\resizebox{0.93\linewidth}{!}{$\displaystyle \loss{val}=\loss{rec}+\nu_{\mathrm{nce}}\,\loss{nce},\qquad
\loss{rec}=\frac1{|\mathcal V|}\sum_{l\in\mathcal V}\left[1-\cos\!\left(g_v(\dvec z_l),e(v_l)\right)+\frac{1}{F}\left\|g_n(\dvec z_l)-\mathrm{num}(v_l)\right\|^2\right],$}
\label{eq:lvalrec}
\end{equation}
\begin{equation}
\loss{nce}=\frac{1}{|\mathcal V|}\sum_{l\in\mathcal V}\ell_{\mathcal C}(\dvec z_l,v_l),\qquad
\ell_{\mathcal C}(\dvec x,v)=-\log\frac{\exp s\bigl(g_v(\dvec x),g_n(\dvec x);v\bigr)}{\sum_{c\in\mathcal C}\exp s\bigl(g_v(\dvec x),g_n(\dvec x);c\bigr)},
\label{eq:lnce}
\end{equation}
where
\begin{itemize}[leftmargin=1.4em,itemsep=1pt,topsep=2pt]
\item $\mathcal V$ is the set of sampled latents; $\dvec z_l\in\real^d$ is sampled latent $l$ (a visible-slot latent from $\mathrm{Enc}_p$ or a hidden-slot latent from $\mathrm{Enc}_h$), and $v_l$ is the value stored in that slot;
\item $g_v:\real^d\to\real^E$ and $g_n:\real^d\to\real^F$ are the text and numeric outputs of the value head;
\item $e(v)\in\real^E$ is the frozen, L2-normalised Qwen3-Embedding-0.6B embedding of value text $v$, and $\mathrm{num}(v)\in\real^F$ its numeric features;
\item $\loss{rec}$ (reconstruction) is one minus cosine similarity on the text part plus mean squared error on the numeric part;
\item $\mathcal C=\mathrm{unique}(\{v_l\})$ is the set of distinct values in the sample (the candidates), and $\ell_{\mathcal C}(\dvec x,v)$ is the softmax cross-entropy that ranks the true value $v$ above every other candidate $c\in\mathcal C$, using the match score $s$ of \cref{eq:match} ($\tau=0.05$) as logit;
\item $\nu_{\mathrm{nce}}$ weights only the contrastive term.
\end{itemize}

\paragraph{Value matching on predicted latents $\loss{pval}$.} The same ranking test is applied to \emph{predicted} latents, so that a prediction decodes to the exact next value:
\begin{equation}
\loss{pval}=\frac{1}{|\mathcal{B}|}\sum_{b\in\mathcal{B}}\frac{1}{|\mathcal P_b|}\sum_{l\in\mathcal P_b}\ell_{\mathcal C_p}(\hat{\dvec x}_l,v_l),
\label{eq:lpval}
\end{equation}
where
\begin{itemize}[leftmargin=1.4em,itemsep=1pt,topsep=2pt]
\item $\mathcal B$ is the list of non-empty slot classes among seven: changed form fields, other changed page slots, new slots, a random sample of unchanged slots, changed database slots, other database slots, and the carried database slots $\mathcal H_{\mathrm{car}}$ of \cref{eq:lcarry}, which enter the average twice ($w_{\mathrm{car}}=2$), each time with a fresh sample;
\item $\mathcal P_b$ is the sample of predicted latents of class $b$ (at most 4,000; 2,000 for unchanged slots);
\item $\hat{\dvec x}_l\in\real^d$ is predicted latent $l$ (a next-page slot latent $\hat{\dvec z}^s$ or a database latent $\hat{\dvec h}$), and $v_l$ is its true next value;
\item $\mathcal C_p$ is the candidate set: the union of the true values in this predicted sample and in the encoder sample of $\loss{val}$; $\ell_{\mathcal C_p}$ is the ranking cross-entropy of \cref{eq:lnce} with this candidate set.
\end{itemize}
The candidate set is finite (values in the batch), so this is a matching test: the predicted latent, decoded by the value head, must rank the true next value above all other candidate values.

\paragraph{Total loss.} The total training loss $\loss{}$ is the weighted sum
\begin{equation}
\loss{}=w_{\mathrm{pred}}\loss{pred}+\alpha\loss{hid}+\beta\loss{roll}+\eta\loss{dry}+\lambda\loss{sig}+\gamma\loss{IDM}+\delta\loss{exist}+\nu\loss{val}+w_{\mathrm{pval}}\loss{pval},
\label{eq:total}
\end{equation}
with weights $1,1,0.5,1,0.02,1,0.5,1,0.5$ and $\nu_{\mathrm{nce}}=0.5$, that is
\begin{equation}
\loss{}=\loss{pred}+\loss{hid}+0.5\loss{roll}+\loss{dry}+0.02\loss{sig}+\loss{IDM}+0.5\loss{exist}+\loss{val}+0.5\loss{pval},
\label{eq:total-jepa}
\end{equation}
where $\loss{val}=\loss{rec}+0.5\loss{nce}$ and $\loss{hid}$ includes the carry term of \cref{eq:lcarry}. Targets come from EMA copies of the tokenizer, the page encoder and the hidden encoder.

\subsection{Training settings}

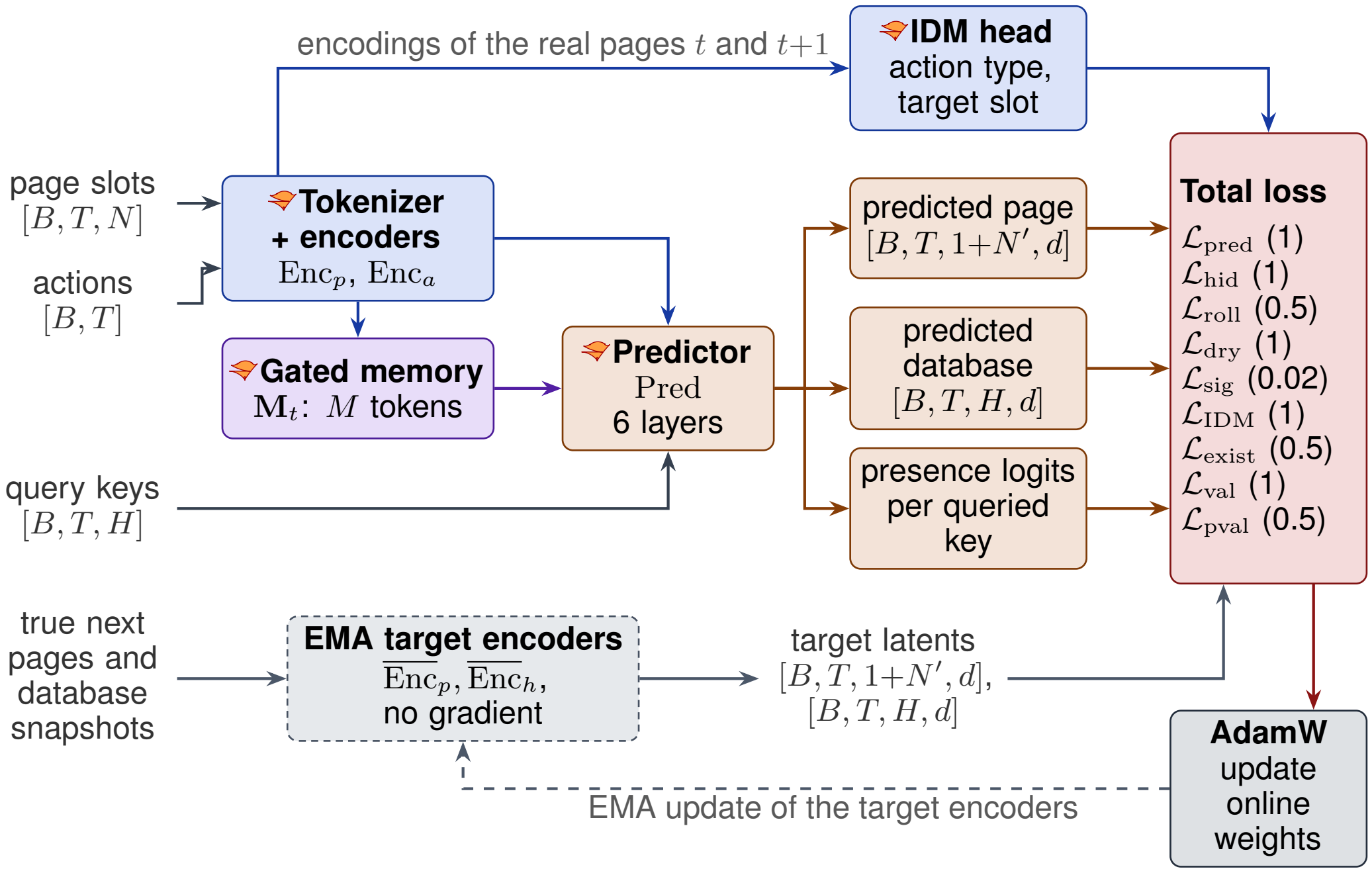
\begin{figure}[H]
\centering
\begin{tikzpicture}[x=1cm,y=1cm,
  box/.style={figmod=#1,text width=2.5cm,minimum height=1.0cm,font={\sffamily\footnotesize\hyphenpenalty=10000\exhyphenpenalty=10000}},
  io/.style={font=\sffamily\footnotesize,align=center,text=black!80,inner sep=1pt,text width=1.8cm},
  lab/.style={font=\sffamily\footnotesize,text=black!65,inner sep=1.5pt}]
  \node[io] (b1) at (0.9,4.65) {page slots\\$[B,T,N]$};
  \node[io] (b2) at (0.9,3.65) {actions\\$[B,T]$};
  \node[io] (b3) at (0.9,1.6) {query keys\\$[B,T,H]$};
  \node[box=colEnc] (enc) at (3.65,4.3) {{\flameicon}\,\textbf{Tokenizer + encoders}\\$\mathrm{Enc}_p$, $\mathrm{Enc}_a$};
  \node[box=colMem] (mem) at (3.65,2.8) {{\flameicon}\,\textbf{Gated memory}\\$\mathbf M_t$: $M$ tokens};
  \node[box=colPred,text width=1.9cm] (prd) at (6.75,2.8) {{\flameicon}\,\textbf{Predictor} $\mathrm{Pred}$\\6 layers};
  \node[box=colPred,text width=2.15cm] (o1) at (9.75,4.4) {predicted page\\$[B,T,1{+}N',d]$};
  \node[box=colPred,text width=2.15cm] (o2) at (9.75,3.0) {predicted database\\$[B,T,H,d]$};
  \node[box=colPred,text width=2.15cm] (o3) at (9.75,1.6) {presence logits\\per queried key};
  \node[box=colEnc,text width=2.15cm] (idm) at (9.75,6.0) {{\flameicon}\,\textbf{IDM head}\\action type, target slot};
  \node[box=colLoss,text width=1.75cm,minimum height=4.5cm,align=left] (loss) at (12.75,3.1)
    {\textbf{Total loss}\\[3pt]$\loss{pred}$ (1)\\$\loss{hid}$ (1)\\$\loss{roll}$ (0.5)\\$\loss{dry}$ (1)\\$\loss{sig}$ (0.02)\\$\loss{IDM}$ (1)\\$\loss{exist}$ (0.5)\\$\loss{val}$ (1)\\$\loss{pval}$ (0.5)};
  \node[box=colData,text width=1.75cm] (opt) at (12.75,-1.2) {\textbf{AdamW}\\update online weights};
  \node[io] (t0) at (0.9,-0.1) {true next pages and database snapshots};
  \node[box=colTarget,dash pattern=on 2pt off 1.5pt,text width=3.3cm] (tgt) at (4.7,-0.1) {\textbf{EMA target encoders}\\$\overline{\mathrm{Enc}}_p,\overline{\mathrm{Enc}}_h$, no gradient};
  \node[io,text width=2.4cm] (tl) at (8.9,-0.1) {target latents\\$[B,T,1{+}N',d]$, $[B,T,H,d]$};
  \draw[figarr=colInput] (b1.east) -- (b1.east -| enc.west);
  \draw[figarr=colInput] (b2.east) -- ++(0.25,0) |- ([yshift=-0.3cm]enc.west);
  \draw[figarr=colEnc]   (enc) -- (mem);
  \draw[figarr=colEnc]   (enc.east) -| (prd.north);
  \draw[figarr=colMem]   (mem.east) -- (mem.east -| prd.west);
  \draw[figarr=colInput] (b3) -| (prd.south);
  \draw[figarr=colPred]  (prd.east) -- ++(0.3,0) |- (o1.west);
  \draw[figarr=colPred]  (prd.east) -- (prd.east -| o2.west);
  \draw[figarr=colPred]  (prd.east) -- ++(0.3,0) |- (o3.west);
  \foreach \o in {o1,o2,o3} \draw[figarr=colPred] (\o.east) -- (\o.east -| loss.west);
  \draw[figarr=colEnc] ([xshift=-0.8cm]enc.north) |- node[pos=0.75,above,lab]{encodings of the real pages $t$ and $t{+}1$} (idm.west);
  \draw[figarr=colEnc] (idm.east) -| (loss.north);
  \draw[figarr=colTarget] (t0) -- (tgt);
  \draw[figarr=colTarget] (tgt) -- (tl);
  \draw[figarr=colTarget] (tl.east) -| ([xshift=-0.45cm]loss.south);
  \draw[figarr=colLoss]  ([xshift=0.45cm]loss.south) -- ([xshift=0.45cm]opt.north);
  \draw[figarr=colTarget,dashed] (opt.west) -| (tgt.south);
  \node[below,lab] at (8.4,-1.2) {EMA update of the target encoders};
\end{tikzpicture}
\caption{\textbf{One ERP-JEPA training step.} A batch has $B=32$ recordings with $T$ steps, $N$ slots per page ($N'$ on the next page) and $H$ queried database keys. The online stack predicts latents of width $d$; the true next pages and database snapshots pass through the EMA target encoders (dashed, no gradient). The inverse-dynamics (IDM) head sees only the encodings of the real pages before and after an action. The loss box lists the nine weighted terms. Flame: trained by gradient.}
\label{fig:training}
\end{figure}

\Cref{fig:training} shows one training step, and settings are listed in \cref{tab:hparams}. Weight decay is not applied to biases and normalisation parameters. A training item is one recording, read from its first look page for at most 64 actions; a batch holds 32 recordings drawn at random. Training runs for 12,000 updates. The checkpoint is chosen on the development split. The EMA decay rises from 0.996 to 1 over the 12,000 updates on a cosine schedule.

\needspace{12\baselineskip}
\section{Hyperparameter table}
\label{app:hyperparams}

{\small
\begin{longtable}{@{}>{\raggedright\arraybackslash}p{6.3cm}>{\raggedright\arraybackslash}p{\dimexpr\textwidth-6.3cm-2\tabcolsep\relax}@{}}
\caption{\textbf{Training configuration of ERP-JEPA.} The same settings are used for ERPNext and for telecom. Sample sizes are upper limits per training step; each is explained with its loss in \cref{app:losses}.}\label{tab:hparams}\\
\toprule
Setting & Value \\
\midrule\endfirsthead
\toprule
Setting & Value \\
\midrule\endhead
\bottomrule\endfoot
\multicolumn{2}{@{}l}{\textit{Architecture}} \\
Width $d$ / attention heads & 256 / 8 \\
Page-encoder / predictor layers & 4 / 6 \\
Hidden-encoder MLP blocks & 2 \\
Memory tokens $M$ & 8 \\
Slot kinds (10 visible, 4 hidden) / action types & 14 / 7 \\
Text embedding size $E$ / numeric features $F$ & 1,024 / 36 \\
Dropout & 0 \\
Trainable parameters & 19,662,894 \\
\midrule
\multicolumn{2}{@{}l}{\textit{Optimisation}} \\
Optimiser & AdamW, betas (0.9, 0.95), weight decay 0.05 \\
Learning rate & $3\times10^{-4}$; 500-update linear warm-up, cosine decay to 2\% over $K=12{,}000$ updates \\
Gradient clipping & norm 1.0 \\
Batch & 32 recordings of at most 64 actions, read from the first look page \\
Target encoders & EMA, $m_k$ from 0.996 to 1 over $K$ \\
Checkpoint & chosen on the development split (\cref{sec:training}) \\
Random seeds & 17, 18, 19 \\
\midrule
\multicolumn{2}{@{}l}{\textit{Losses and sampling}} \\
Loss weights $w_{\mathrm{pred}},\alpha,\beta,\eta,\lambda,\gamma,\delta,\nu,w_{\mathrm{pval}}$ & 1, 1, 0.5, 1, 0.02, 1, 0.5, 1, 0.5 \\
Carry weight $w_{\mathrm{car}}$ / presence weight in $\loss{dry}$ & 2 / 1 \\
Hidden-slot cap (train / development) & 96 / 192 \\
Rollout horizon / chains & 3 / 96 \\
SIGReg samples / directions / knots / range & 2,048 / 1,024 / 17 / [0, 3] \\
Value samples per group ($\loss{val}$) & 12,000 \\
Predicted-value samples per class ($\loss{pval}$) & 4,000 (2,000 for unchanged visible slots) \\
Match temperature $\tau$ & 0.05 \\
Presence negatives per step ($\loss{exist}$) & up to 24 leaving keys, up to 64 catalogue keys, 8 random keys; weight 11 on keys present in 3--97\% of cases and on the missing element of a stopped recording \\
\midrule
\multicolumn{2}{@{}l}{\textit{Dry run}} \\
Catalogue per action signature & keys in at least 2\% (and at least 3) of training occurrences, at most 320 \\
Slots per predicted page & at most 192, presence logit $>0$ \\
Rejection threshold on $p^{\mathrm{ok}}$ & 0.5 \\
Candidate values per goal field & goal value and up to 399 training values \\
\end{longtable}
}

\section{Prompts and search procedures}
\label{app:baselines}
\label{app:prompts}

\subsection{Language model}

Qwen3.5-2B \cite{qwen35_2026} is used with its released weights (revision \code{15852e8} of the model repository), without fine-tuning. It is served with vLLM (version 0.36.0rc1, a development build) through the chat endpoint, with the model's own chat template, a context of 32,768 tokens and text input only (the server's \texttt{-{}-language-model-only} mode; the model is given no image). Every request is one user message with no system prompt, sampled at temperature 0.7 with at most 16,000 output tokens; all other sampling settings are the server's defaults. A request sets no thinking switch: the model writes its reasoning as part of its answer, before the final line. Each task is asked once.

\subsection{Prompts on ERPNext}

\paragraph{Plan pick.} The prompt has these parts, in this order:
\begin{enumerate}[leftmargin=1.6em,itemsep=0pt,topsep=2pt]
\item one line saying that the model operates an ERPNext system for the company, and the task in words;
\item the look pages as text: for each page its route, document type and status, the fields with their values, the list rows with column headers, the buttons and the tabs;
\item a panel of ``values read from the system now, before any step'': the stock of the task's items in each warehouse and the fields of the task's records in which the goal is stated. These are the same values as on the panels that ERP-JEPA's look pages carry (\cref{sec:architectures});
\item a description of each of the nine business steps, saying how it is carried out in the web interface, and that a plan stops at the first step the system rejects;
\item three general facts: a draft order has to be submitted before a delivery or an invoice can be made from it, and cannot be submitted twice; stock in a warehouse cannot go below zero; a delivery, receipt or invoice cannot exceed the ordered quantity;
\item the five plans, as numbered steps with their arguments and the real record names;
\item the instruction: exactly one of the plans completes the task; work out what each step will do; give the letter on the last line.
\end{enumerate}

\paragraph{With the dry run.} After the plans (part 6) the prompt adds: ``A simulator of this system, learned from recordings of earlier work in it, made a dry run of each plan. A dry run shows what the system would do without changing any record. The simulator can be wrong.'' One line per plan follows with the verdict of its dry run (\cref{app:dryrun}).
No score is shown and nothing tells the model to follow the lines.

\paragraph{Rule tasks.} The prompt gives two plans, one that works and one recorded plan that fails, in an order drawn per task. The prompt describes only the step types these tasks use and omits the three general facts. In the arm \emph{rules told} the prompt adds, before the step list, the six rules in words: for Government customers goods leave from Finished Goods only and the order is invoiced only after full delivery; for Individual customers the order is invoiced in full before any goods leave and ships complete in one delivery; for Non Profit customers goods leave from Stores only and a delivery note carries at most 8 units of an item.

\paragraph{Writing a plan.} The prompt has parts 1 to 3 as above, the step list, and the instruction to write a plan as a list on the last line. A parser checks the form only: known step names, required and allowed arguments, positive whole quantities, one of the four warehouses, record names of the task.

\subsection{Prompts on telecom}

The prompt holds the ticket; the benchmark's manual for the solo agent (its policy text, in the arm with the manual); the current state (date, the phone's status and settings, the account, and each of the ticket's checks with its current value); the list of tools with their descriptions; the five plans; and the same closing instruction. In the arm \emph{manual not told} the manual and the tool descriptions are removed, and tool names with their argument forms and allowed values remain. With the dry run, the same sentence about the simulator is followed by one line per plan with the verdict of its dry run.

\subsection{Dry-run-guided plan search}
\label{app:search}

Both searches start from the plan the language model wrote, use the dry run of \cref{app:dryrun} as judge, never ask the language model again, and contain no hand-written stock arithmetic or business rule.

\paragraph{ERPNext.} Each round takes the plans kept so far and builds every plan that differs from one of them by one edit, up to a length of eight steps. If the dry run rejects step $k$, the edits are: remove step $k$; replace it by the same step with one argument changed; insert one step in front of it. If the dry run accepts all steps but predicts a wrong end, the edits are: remove or replace any step, or add a step at the end. Steps are drawn from the step types these tasks use, with their allowed arguments. Quantities are the ordered quantities and the stock levels of the task, and whole numbers that occur in a predicted error message. All new plans are rehearsed, and the three that the dry run rates best are kept. The search runs for at most eight rounds and stops when the best plan is predicted to complete the task; the best plan seen is returned.

\paragraph{Telecom.} The search keeps one plan. A round tries every plan obtained by appending one call from a fixed list of the known calls with their allowed arguments, or by deleting one step. If no such edit improves the rating, it tries appending two calls. A plan is rated by the predicted probability that all checks of the ticket hold after the last step, plus the share of \emph{necessary conditions} that hold on the predicted last page. The best candidate replaces the current plan only if its rating is strictly higher. The search runs for at most eight rounds and stops when the dry run predicts that the ticket is resolved.

\paragraph{Scoring the final plan.} On ERPNext the final plan of every task is carried out on a live site restored to the task's starting situation, with the six rules installed for rule tasks, and counts when every step is accepted and the database ends as the task asks. On telecom it is run on a fresh simulator in the task's starting state and counts when every check of the task holds at the end.

\subsection{The verifier}
\label{app:verifier}

The verifier of \cref{sec:rehearse} reads the look pages, the goal and the whole plan, and predicts no state. The look pages are encoded by a slot tokenizer and a 4-layer page encoder of the same design as ERP-JEPA's, with the same frozen text vectors. The plan enters as one token per action (action type, target key, typed text, position, and the business step it belongs to), the goal as one token per goal field with the value asked for, and one further token stands for the whole plan. Six layers follow; in each, the page tokens attend to themselves, the plan and goal tokens attend to themselves, and the plan and goal tokens attend to the page tokens. A linear head at the last action of each business step gives three classes (accepted, rejected with an error dialog, element missing), and a second head at the plan token says whether the goal is met. The labels are what the live system did in the training recordings; the steps after a rejected step, and the goal of a plan with a rejected step, have no label. The loss is the cross-entropy of the step classes plus the binary cross-entropy of the goal. Training uses the recordings, optimiser, schedule, batch, number of updates and checkpoint choice of ERP-JEPA (\cref{tab:hparams}), with three seeds.

The verdict names the first step whose probability of being accepted is below 0.5, with its reason, or says that all steps are accepted and whether the goal is met. It is written into the prompt in the sentences used for ERP-JEPA's verdict, without a predicted message or predicted values. The score used in the search is the sum of the log-probabilities that each step is accepted plus the log-probability that the goal is met. Prompts, search and the scoring of final plans are otherwise those used with ERP-JEPA.

\section{Additional results}
\label{app:breakdowns}

\Cref{tab:breakdown-erp} gives the ERPNext results including the \emph{rules told} arm, which the main tables leave out. \Cref{tab:subsets-tau} gives the two telecom subsets discussed in \cref{sec:results}.

\begin{table}[H]
\centering\small
\caption{\textbf{ERPNext, test split, all arms.} Percentage of tasks solved. In the last column the final plan of the search is carried out on live ERPNext. ``--'': not run.}
\label{tab:breakdown-erp}
\vspace{4pt}
\begin{tabular}{@{}lccc@{}}
\toprule
 & Plan pick (300) & Rule tasks (334) & Own plan, search (634) \\
\midrule
LLM alone & 53.7 & 43.1 & 3.6 \\
LLM, rules told, no dry run & -- & 76.9 & -- \\
LLM + ERP-JEPA & 84.8 $\pm$ 1.1 & 93.5 $\pm$ 1.5 & 50.6 $\pm$ 4.1 \\
Control: another task's pages & 38.7 & 60.2 & 6.5 \\
\bottomrule
\end{tabular}
\end{table}

\begin{table}[H]
\centering\small
\caption{\textbf{Telecom plan pick on two subsets of the test split.} The benchmark's own 40 test tasks, and the 231 tickets caused by six or more faults at once.}
\label{tab:subsets-tau}
\vspace{4pt}
\begin{tabular}{@{}lcccc@{}}
\toprule
 & \multicolumn{2}{c}{Benchmark's own test tasks (40)} & \multicolumn{2}{c}{Six or more faults (231)} \\
\cmidrule(lr){2-3}\cmidrule(lr){4-5}
 & manual given & not told & manual given & not told \\
\midrule
LLM alone & 32.5 & 42.5 & 33.3 & 28.6 \\
LLM + ERP-JEPA & 87.5 $\pm$ 2.5 & 91.7 $\pm$ 7.2 & 90.6 $\pm$ 0.7 & 96.0 $\pm$ 1.6 \\
\bottomrule
\end{tabular}
\end{table}

\clearpage
\section*{ICWM Paper Checklist}

\begin{enumerate}

\item {\bf Claims}
    \item[] Question: Do the main claims made in the abstract and introduction accurately reflect the paper's contributions and scope?
    \item[] Answer: \answerYes{}
    \item[] Justification: The claims about the three planning experiments in two environments are tested in \cref{sec:results} (\cref{tab:results-erp}); their scope (one ERPNext deployment with synthetic records, one public benchmark domain, one language model) is stated in \cref{sec:conclusion}.

\item {\bf Limitations}
    \item[] Question: Does the paper discuss the limitations of the work performed by the authors?
    \item[] Answer: \answerYes{}
    \item[] Justification: The paragraph ``Limitations and future directions'' in \cref{sec:conclusion}.

\item {\bf Theory assumptions and proofs}
    \item[] Question: For each theoretical result, does the paper provide the full set of assumptions and a complete (and correct) proof?
    \item[] Answer: \answerNA{}
    \item[] Justification: The paper has no theoretical results.

    \item {\bf Experimental result reproducibility}
    \item[] Question: Does the paper fully disclose all the information needed to reproduce the main experimental results of the paper to the extent that it affects the main claims and/or conclusions of the paper (regardless of whether the code and data are provided or not)?
    \item[] Answer: \answerYes{}
    \item[] Justification: Data and splits (\cref{sec:data}, \cref{app:data-details}), architecture (\cref{sec:architectures}, \cref{app:arch}), losses and training (\cref{app:losses,app:training}), hyperparameters (\cref{app:hyperparams}), the dry run (\cref{app:dryrun}), prompts and search procedures (\cref{app:prompts}) and the construction of the experiments (\cref{sec:evaluation}). The last step of the ERPNext plan search needs a live site that is not released (\cref{app:repro}).
    \item[] Guidelines:
    \begin{itemize}
        \item The answer NA means that the paper does not include experiments.
        \item If the paper includes experiments, a No answer to this question will not be perceived well by the reviewers: Making the paper reproducible is important, regardless of whether the code and data are provided or not.
        \item If the contribution is a dataset and/or model, the authors should describe the steps taken to make their results reproducible or verifiable. 
        \item Depending on the contribution, reproducibility can be accomplished in various ways. For example, if the contribution is a novel architecture, describing the architecture fully might suffice, or if the contribution is a specific model and empirical evaluation, it may be necessary to either make it possible for others to replicate the model with the same dataset, or provide access to the model. In general. releasing code and data is often one good way to accomplish this, but reproducibility can also be provided via detailed instructions for how to replicate the results, access to a hosted model (e.g., in the case of a large language model), releasing of a model checkpoint, or other means that are appropriate to the research performed.
        \item While ICWM does not require releasing code, the conference does require all submissions to provide some reasonable avenue for reproducibility, which may depend on the nature of the contribution. For example
        \begin{enumerate}
            \item If the contribution is primarily a new algorithm, the paper should make it clear how to reproduce that algorithm.
            \item If the contribution is primarily a new model architecture, the paper should describe the architecture clearly and fully.
            \item If the contribution is a new model (e.g., a large language model), then there should either be a way to access this model for reproducing the results or a way to reproduce the model (e.g., with an open-source dataset or instructions for how to construct the dataset).
            \item We recognize that reproducibility may be tricky in some cases, in which case authors are welcome to describe the particular way they provide for reproducibility. In the case of closed-source models, it may be that access to the model is limited in some way (e.g., to registered users), but it should be possible for other researchers to have some path to reproducing or verifying the results.
        \end{enumerate}
    \end{itemize}

\item {\bf Open access to data and code}
    \item[] Question: Does the paper provide open access to the data and code, with sufficient instructions to faithfully reproduce the main experimental results, as described in supplemental material?
    \item[] Answer: \answerYes{}
    \item[] Justification: The dataset (CC-BY-4.0) and the code (MIT) are released with this paper; the links and contents are given in \cref{app:repro}, and the code repository lists the commands for data preparation, training and the experiments.
    \item[] Guidelines:
    \begin{itemize}
        \item The answer NA means that paper does not include experiments requiring code.
        \item Please see the ICWM code and data submission guidelines (as published by the ICWM organizers) for more details.
        \item While we encourage the release of code and data, we understand that this might not be possible, so ``No'' is an acceptable answer. Papers cannot be rejected simply for not including code, unless this is central to the contribution (e.g., for a new open-source benchmark).
        \item The instructions should contain the exact command and environment needed to run to reproduce the results. See the ICWM code and data submission guidelines for more details.
        \item The authors should provide instructions on data access and preparation, including how to access the raw data, preprocessed data, intermediate data, and generated data, etc.
        \item The authors should provide scripts to reproduce all experimental results for the new proposed method and baselines. If only a subset of experiments are reproducible, they should state which ones are omitted from the script and why.
        \item Providing as much information as possible in supplemental material (appended to the paper) is recommended, but including URLs to data and code is permitted.
    \end{itemize}

\item {\bf Experimental setting/details}
    \item[] Question: Does the paper specify all the training and test details (e.g., data splits, hyperparameters, how they were chosen, type of optimizer, etc.) necessary to understand the results?
    \item[] Answer: \answerYes{}
    \item[] Justification: \Cref{sec:training}, \cref{tab:split-main}, \cref{tab:hparams} and \cref{app:prompts}; the development split is used only for checkpoint selection and for fixing prompts and search settings.

\item {\bf Experiment statistical significance}
    \item[] Question: Does the paper report error bars suitably and correctly defined or other appropriate information about the statistical significance of the experiments?
    \item[] Answer: \answerYes{}
    \item[] Justification: Results with ERP-JEPA are reported as mean $\pm$ standard deviation over three training runs (in experiments 1 and 2 each with a fresh answer of the language model); single-run arms are marked as such, and the ERPNext plan-pick gain carries a 95\% interval over tasks (\cref{sec:evaluation}, paragraph ``Reporting''; \cref{sec:results}).

\item {\bf Experiments compute resources}
    \item[] Question: For each experiment, does the paper provide sufficient information on the computer resources (type of compute workers, memory, time of execution) needed to reproduce the experiments?
    \item[] Answer: \answerYes{}
    \item[] Justification: \Cref{app:repro} (paragraph ``Compute'') gives the GPU and the training time of a run; \cref{sec:training} gives the training length.
    
\item {\bf Code of ethics}
    \item[] Question: Does the research conducted in the paper conform, in every respect, with the ICWM Code of Ethics (as published by the ICWM organizers)?
    \item[] Answer: \answerYes{}
    \item[] Justification: The ERPNext data come from a self-hosted deployment with one fictitious company and synthetic records, and the telecom data from a public benchmark simulator; no personal data or human subjects are involved.
    \item[] Guidelines:
    \begin{itemize}
        \item The answer NA means that the authors have not reviewed the ICWM Code of Ethics.
        \item If the authors answer No, they should explain the special circumstances that require a deviation from the Code of Ethics.
    \end{itemize}

\item {\bf Broader impacts}
    \item[] Question: Does the paper discuss both potential positive societal impacts and negative societal impacts of the work performed?
    \item[] Answer: \answerNA{}
    \item[] Justification: This work is primarily methodological and is evaluated in simulated benchmarks and controlled environments. We do not anticipate direct negative societal impacts from the work as presented.
    
\item {\bf Safeguards}
    \item[] Question: Does the paper describe safeguards that have been put in place for responsible release of data or models that have a high risk for misuse (e.g., pretrained language models, image generators, or scraped datasets)?
    \item[] Answer: \answerNA{}
    \item[] Justification: The released data are synthetic records of one self-hosted ERPNext deployment and recordings of a public benchmark simulator, and no trained model weights are released; neither the data nor the code carries a high risk of misuse.

\item {\bf Licenses for existing assets}
    \item[] Question: Are the creators or original owners of assets (e.g., code, data, models), used in the paper, properly credited and are the license and terms of use explicitly mentioned and properly respected?
    \item[] Answer: \answerYes{}
    \item[] Justification: ERPNext, Frappe, $\tau^2$-bench and the Qwen models are cited; their licences are listed in \cref{app:repro} (paragraph ``Existing assets''), and the versions used are given in \cref{sec:data} (ERPNext), \cref{app:repro} ($\tau^2$-bench) and \cref{app:prompts} (Qwen3.5-2B).

\item {\bf New assets}
    \item[] Question: Are new assets introduced in the paper well documented and is the documentation provided alongside the assets?
    \item[] Answer: \answerYes{}
    \item[] Justification: The dataset is described in \cref{sec:data} and \cref{app:data-details}, and its card documents every file and field; the code repository documents installation and commands. Licences are given in \cref{app:repro}.
    \item[] Guidelines:
    \begin{itemize}
        \item The answer NA means that the paper does not release new assets.
        \item Researchers should communicate the details of the dataset/code/model as part of their submissions via structured templates. This includes details about training, license, limitations, etc. 
        \item The paper should discuss whether and how consent was obtained from people whose asset is used.
    \end{itemize}

\item {\bf Crowdsourcing and research with human subjects}
    \item[] Question: For crowdsourcing experiments and research with human subjects, does the paper include the full text of instructions given to participants and screenshots, if applicable, as well as details about compensation (if any)? 
    \item[] Answer: \answerNA{}
    \item[] Justification: No crowdsourcing or human subjects; all interactions are produced by program code.
    \item[] Guidelines:
    \begin{itemize}
        \item The answer NA means that the paper does not involve crowdsourcing nor research with human subjects.
        \item Including this information in the supplemental material is fine, but if the main contribution of the paper involves human subjects, then as much detail as possible should be included in the main paper. 
        \item According to the ICWM Code of Ethics, workers involved in data collection, curation, or other labor should be paid at least the minimum wage in the country of the data collector. 
    \end{itemize}

\item {\bf Institutional review board (IRB) approvals or equivalent for research with human subjects}
    \item[] Question: Does the paper describe potential risks incurred by study participants, whether such risks were disclosed to the subjects, and whether Institutional Review Board (IRB) approvals (or an equivalent approval/review based on the requirements of your country or institution) were obtained?
    \item[] Answer: \answerNA{}
    \item[] Justification: No human subjects are involved.
    \item[] Guidelines:
    \begin{itemize}
        \item The answer NA means that the paper does not involve crowdsourcing nor research with human subjects.
        \item Depending on the country in which research is conducted, IRB approval (or equivalent) may be required for any human subjects research. If you obtained IRB approval, you should clearly state this in the paper. 
        \item We recognize that the procedures for this may vary significantly between institutions and locations, and we expect authors to adhere to the ICWM Code of Ethics and the guidelines for their institution. 
    \end{itemize}

\end{enumerate}

\end{document}